\pdfoutput=1
\ifdefined\pdfsuppressptexinfo \pdfsuppressptexinfo=-1 \fi
\documentclass[11pt]{article}

\usepackage[preprint]{acl}

\usepackage{times}
\usepackage{latexsym}
\usepackage[T1]{fontenc}
\usepackage[utf8]{inputenc}
\usepackage{microtype}
\usepackage{inconsolata}
\usepackage{graphicx}

\usepackage{amsmath}
\usepackage{amssymb}
\usepackage{amsfonts}
\usepackage{mathtools}
\usepackage{algorithm}
\usepackage{algpseudocode}
\usepackage{booktabs}
\usepackage{multirow}
\usepackage{array}
\usepackage{tabularx}
\usepackage{tcolorbox}
\usepackage{bbding}
\usepackage{xspace}

\newcommand{\BfPara}[1]{{\noindent\bf#1.}\xspace}
\newcolumntype{I}{!{\color{black!45}\vrule width 0.5pt}}
\newcommand{\tabsetup}{\setlength{\aboverulesep}{0pt}%
  \setlength{\belowrulesep}{0pt}\renewcommand{\arraystretch}{1.0}}
\newcommand{\sd}[1]{\textpm#1}

\newif\ifwithappendix
\withappendixtrue

\title{ORACLE: Offline Reinforcement Learning for Agentic RAG\\
with Cost-Aware Lyapunov Control in Education}

\author{
 \textbf{Hyojun Ahn\textsuperscript{1}},
 \textbf{Emily Jimin Roh\textsuperscript{1}},
 \textbf{Hyowoon Seo\textsuperscript{2}},
 \textbf{Buru Chang\textsuperscript{1}},
 \textbf{Soyi Jung\textsuperscript{3}},
 \textbf{Joongheon Kim\textsuperscript{1}}
\\
 \textsuperscript{1}Korea University,
 \textsuperscript{2}Sungkyunkwan University,
 \textsuperscript{3}Ajou University
\\
 \small{\textbf{Correspondence:} \texttt{joongheon@korea.ac.kr}}
}

\begin{document}
\maketitle

\begin{abstract}
Operators of agentic retrieval-augmented generation (RAG) tutors need to
set an average serving-cost target per query, yet reinforcement-learning
controllers for agentic RAG take no such target. We introduce \textbf{ORACLE} (\underline{O}ffline \underline{R}L
for \underline{A}gentic RAG with \underline{C}ost-aware \underline{L}yapunov
control in \underline{E}ducation), which updates a Lagrangian cost
weight from overrun across queries at deployment through a Lyapunov
queue. Trained offline with implicit Q-learning on a
classroom tutor's logs from roughly 1,500 undergraduates, one checkpoint
per seed keeps the five-seed mean held-out cost below five budgets from
500 to 1,300 units. Without the update, a matched
weight-conditioned policy with a multiplier calibrated on training queries overruns 600 and
700 by 9\% on a later-term, student-disjoint split, and a safety margin
chosen on one shift overruns another, while the update holds both
budgets. Tighter budgets are overrun where the logs rarely answer early;
adding early answers lowers the lowest cost from 398 to 314 units. At
700 ORACLE needs 40\% less measured serving time than the strongest
cost-blind baseline, with audited completeness 1.3 points lower
and 6.7 lower at 450. At 600 and 700 the GPT-4o
judge used as its reward scores it 0.18 above a per-budget cost-tuned
Search-R1 at lower cost.
\end{abstract}

\section{Introduction}
\label{sec:intro}

\begin{figure}[t]
    \centering
    \includegraphics[width=1.00\linewidth]{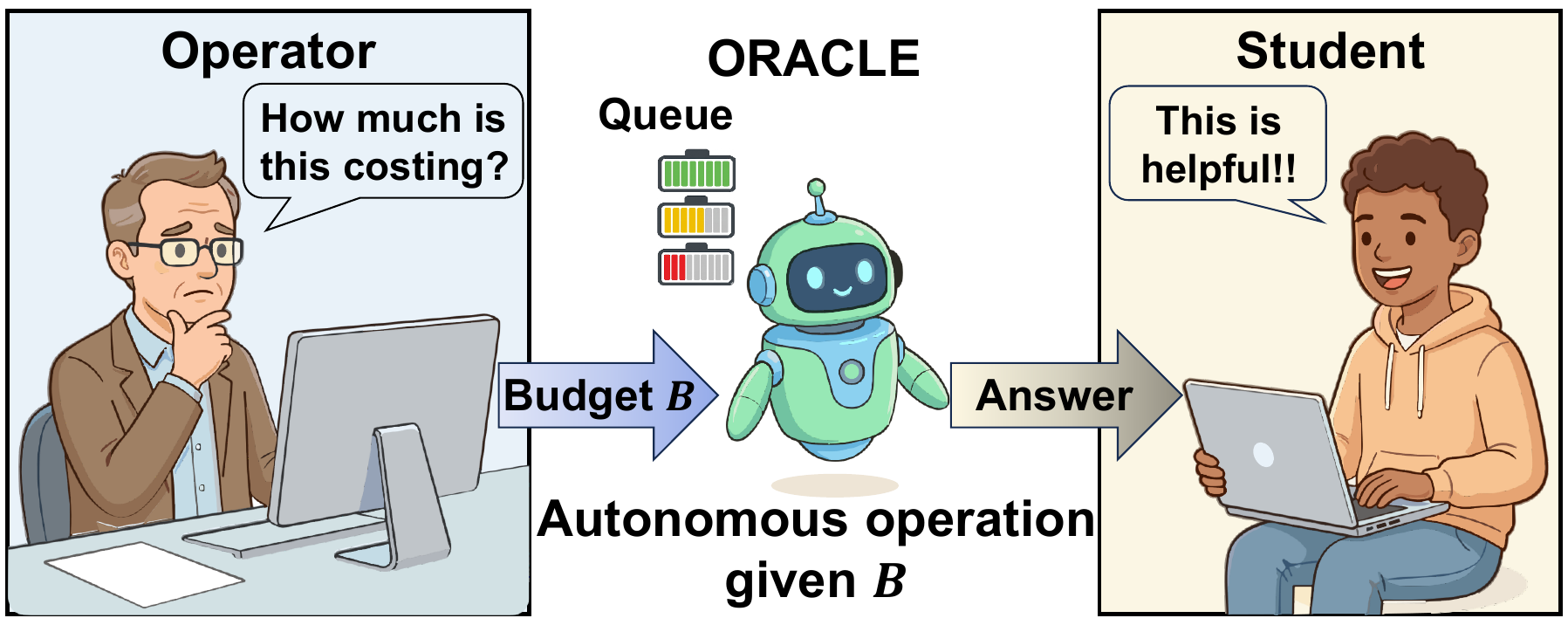}
    \caption{Two sides of a deployed tutor. The operator sets a cost
    budget, and the student reads the answers.}
    \label{fig:concept}
\end{figure}

A large language model (LLM) tutor has to ground its answers in what
the course actually said, so it retrieves from the course materials at
answer time with retrieval-augmented generation~\citep{rag2020}, often
in more than one pass. The tutor therefore operates as an
\emph{agentic RAG} system, interleaving \textsc{Retrieve},
\textsc{Refine}, and \textsc{Answer} steps~\citep{react2023} over an
index built from the course's own notices, slides, and assignments. A
controller can be trained by reinforcement learning (RL) to make those
step decisions on the noisy, multi-step questions students
ask~\citep{searchr12025, r1searcher2025}. But answers are not free.
Each retrieval and each generated token costs GPU time, and the
per-query cost multiplies across every course served on one stack. Optimizing
answer quality alone supplies no mechanism for holding average cost per
query to a budget~\citep{frugalgpt2023, ong2025routellm}, the operator's
side of Figure~\ref{fig:concept}.

RL controllers for agentic RAG optimize answer quality without a
serving-cost target~\citep{searchr12025, r1searcher2025}, and
constrained RL adapts its multiplier during
training~\citep{rcpo2019, pidlagrangian2020}, so neither accepts an
average serving-cost target at deployment. A
weight-conditioned policy~\citep{abels2019dynamic} takes a price, and an
inference-time threshold such as Self-RAG's retrieval
frequency~\citep{selfrag2024} takes a rate; neither is a budget in cost
units. No
agentic RAG controller in Table~\ref{tab:related-comparison} updates its
cost weight from overrun realized across queries.

\begin{figure}[t]
\centering
\includegraphics[width=1.00\linewidth]{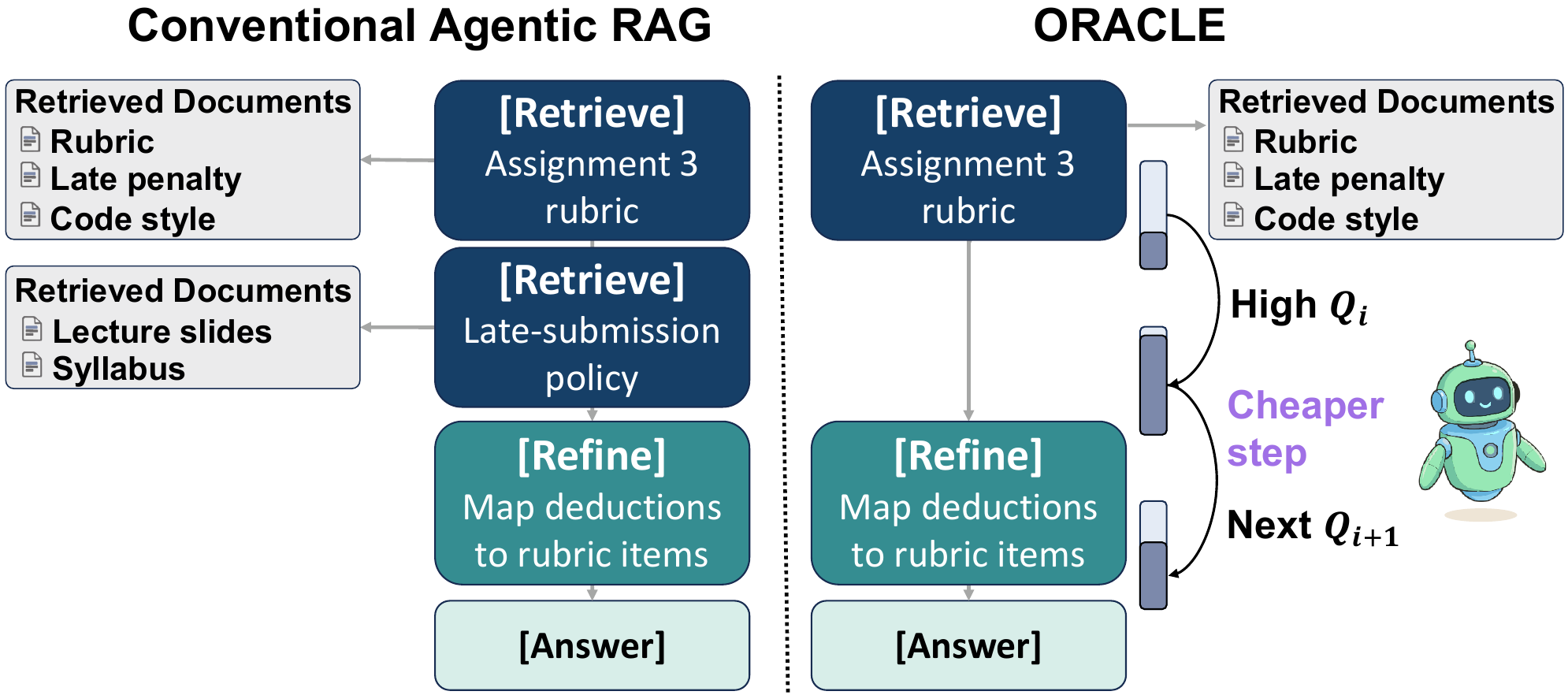}
\caption{Illustrative trajectories, with two retrievals for a
conventional controller and one for ORACLE while its queue is high.
Both then refine and answer; the queue updates between queries.}
\label{fig:behavior}
\end{figure}

\begin{table*}[t]
\centering
\scriptsize
\tabsetup
\setlength{\tabcolsep}{5pt}
\begin{tabular}{@{}l I ccc I l I l@{}}
\toprule
\textbf{Method} & \textbf{Adaptive Retr.} & \textbf{Cost in Reward} & \textbf{Reconfig.\ Budget} & \textbf{Training} & \textbf{Across Queries} \\
\midrule
Budget pacing~\citep{balseiro2020dual} & --  & \CheckmarkBold & \CheckmarkBold & Online dual descent & \CheckmarkBold \\
\midrule
FLARE~\citep{flare2023}               & \CheckmarkBold & \XSolidBrush & \XSolidBrush & None            & \XSolidBrush \\
Self-RAG~\citep{selfrag2024}          & \CheckmarkBold & \XSolidBrush & \XSolidBrush & SFT            & \XSolidBrush \\
CRAG~\citep{crag2024}                 & \CheckmarkBold & \XSolidBrush & \XSolidBrush & SFT            & \XSolidBrush \\
IRCoT~\citep{ircot2023}               & \CheckmarkBold & \XSolidBrush & \XSolidBrush & Prompting      & \XSolidBrush \\
Adaptive-RAG~\citep{adaptiverag2024}  & \CheckmarkBold & \XSolidBrush & \XSolidBrush & SFT classifier & \XSolidBrush \\
Search-R1~\citep{searchr12025}        & \CheckmarkBold & \XSolidBrush & \XSolidBrush & Online PPO     & \XSolidBrush \\
R1-Searcher~\citep{r1searcher2025}    & \CheckmarkBold & \XSolidBrush & \XSolidBrush & Online RL      & \XSolidBrush \\
MBA-RAG~\citep{tang2025mbarag}        & \CheckmarkBold & \CheckmarkBold & \XSolidBrush & Bandit RL      & \XSolidBrush \\
Cost-aware RAR~\citep{hashemi2025costaware} & \CheckmarkBold & \CheckmarkBold & \XSolidBrush & Online RL & \XSolidBrush \\
AnySearch~\citep{sun2026anysearch}    & \CheckmarkBold & \CheckmarkBold & (\CheckmarkBold)$^\dagger$ & Online RL & \XSolidBrush \\
\midrule
\textbf{ORACLE (Ours)} & \CheckmarkBold & \CheckmarkBold & (\CheckmarkBold)$^\ddagger$ & Offline IQL + Lyapunov & \CheckmarkBold \\
\bottomrule
\end{tabular}
\caption{Comparison of agentic RAG methods, with budget pacing for
reference. Cost in Reward: the
training reward charges for cost. Reconfig.\ Budget: an average
per-query cost target that changes at deployment without retraining
(an inference-time retrieval threshold is not one; $^\dagger$partial:
AnySearch takes a per-query search-call count, not an average cost
target; $^\ddagger$met from $500$ up on held-out streams; below,
logged action support and queue extrapolation are not separated,
Section~\ref{sec:eval-pareto}). Across Queries: the budget is an average
fed back as realized overrun from one query to the next, where
constraint-conditioned RL (Section~\ref{sec:related}) fixes a
per-episode threshold.}
\label{tab:related-comparison}
\end{table*}

We introduce \textbf{ORACLE} (\underline{O}ffline \underline{R}L for
\underline{A}gentic RAG with \underline{C}ost-aware
\underline{L}yapunov control in \underline{E}ducation). The operator
sets one average per-query budget $B^{\rm raw}$, and a reflected
\emph{Lyapunov virtual queue} $Q_i$~\citep{neely2010} tracks cumulative
overspending since it last emptied; both enter the policy's state. Each
step is charged by the current queue, so the effective cost weight rises
with overrun instead of being set by hand~\citep{rcpo2019,
pidlagrangian2020}. When spending runs ahead of $B^{\rm raw}$ and the
queue fills, the policy is trained to back off, issuing fewer
\textsc{Retrieve} steps and generating less. Figure~\ref{fig:behavior} illustrates this
substitution. We recover the policy offline with implicit Q-learning
(IQL)~\citep{iql2022, snell2023ilql}, augmenting each logged trajectory
across a range of budgets. One training run yields one checkpoint,
which we evaluate at seven classroom budgets without retraining. We instantiate ORACLE on $2{,}018$ logged trajectories
($1{,}718$ for training)
from a deployed agentic RAG tutor that served roughly $1{,}500$
undergraduates in an introductory programming course taught in Korean
over one semester, and replicate it on
HotpotQA.

\begin{figure*}[t]
\centering
\includegraphics[width=0.98\linewidth]{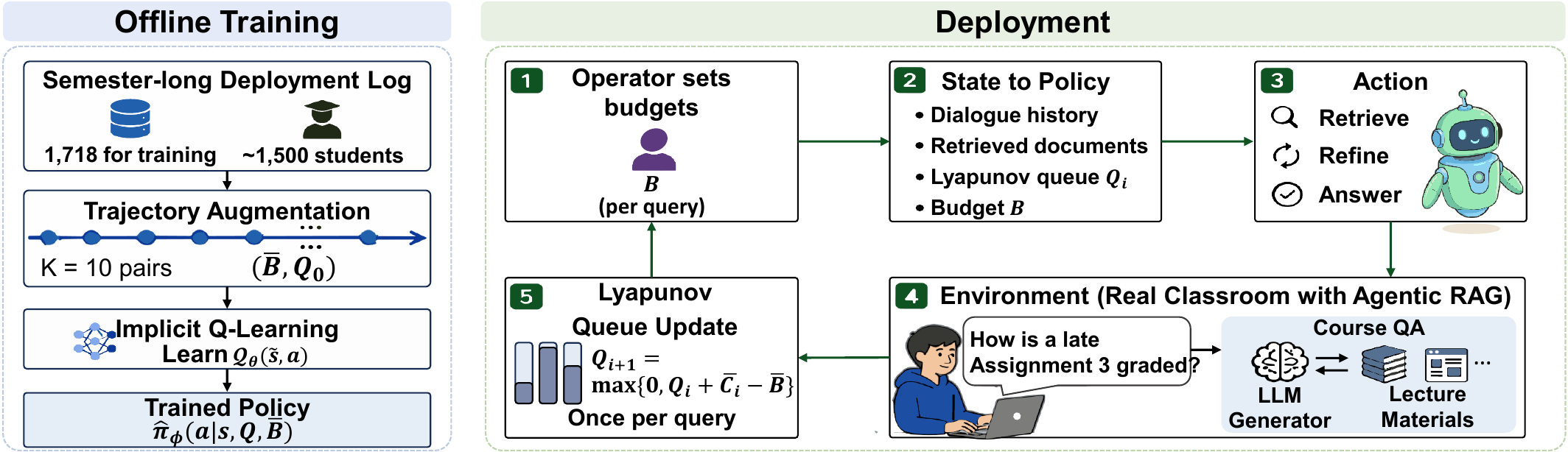}
\caption{ORACLE training and the serving loop. The operator supplies
$B^{\rm raw}$ (shown as $B$), normalized to $\bar B$. Section~\ref{sec:eval}
replays held-out queries through this loop; ORACLE ran live only in the
two-day study.}
\label{fig:workflow}
\end{figure*}

\noindent The main contribution of this paper is evidence that an
offline-trained agentic RAG controller holds an operator's average cost
budget under a shift in the query mix when its cost weight is
updated from realized spend while serving. ORACLE reads that weight from
a reflected queue; a policy conditioned on the weight itself closely matches
every ORACLE point under the same update, and without the update its
identical weights, at a calibrated constant weight, overrun by $8$--$9\%$
under shift. The update is the integral step of budget pacing in online
allocation, here applied to an offline-learned RAG policy. Concretely:

\BfPara{Budget in cost units, read through a queue} We formulate agentic RAG
as a Markov decision process that prices each step by a Lyapunov
queue of cumulative overrun against an operator-set budget. The cost
weight is read from the queue at serving time, so the queue is a
Lagrangian controller's integral term moved from training to
deployment.

\BfPara{One checkpoint per domain across budgets} ORACLE replaces
per-budget retraining with one policy trained offline via IQL on
replays whose initial queue scales with the budget. On held-out classroom
queries its five-run mean cost stays below five tested budgets from
$500$ to $1{,}300$ units, of which those up to $700$ move spending. Under a
later-term, student-disjoint shift it holds $600$ and $700$ where a
calibrated constant weight overruns by $9\%$, and a safety
margin chosen on one shift overruns another; under shift it still
overruns $500$ by $1$--$2\%$. It overruns $450$ by $1.3\%$ and
$260$ by $53\%$; adding forced early answers lowers the lowest cost from
$398$ to $314$ units, and HotpotQA, whose logs answer early more
often, shows the same pattern.

\BfPara{Quality against cost-tuned baselines} The \mbox{GPT-4o} judge that supplies the
training reward scores ORACLE $0.18$ above a per-budget cost-tuned
Search-R1 at $600$ and $700$ at lower cost, and HotpotQA F1 is
$0.021$ higher at matched cost. Evidence that no judge model scores
is weaker: a teaching-assistant audit puts ORACLE's completeness $1.3$ points below the strongest cost-blind
baseline at $700$ ($[-5.8, 3.2]$) and $6.7$ points below at a budget
of $450$ units.

\section{Related Work}
\label{sec:related}

\BfPara{Agentic RAG} Classic RAG~\citep{rag2020, dpr2020}
concatenates a single retrieval with generation; recent work
treats retrieval as an action inside the reasoning loop.
FLARE~\citep{flare2023} and DRAGIN~\citep{su2024dragin} trigger
retrieval on uncertainty, Self-RAG~\citep{selfrag2024} learns retrieval
and critique tokens, CRAG~\citep{crag2024} re-retrieves when confidence
is low, and IRCoT~\citep{ircot2023} decomposes multi-hop queries.
Adaptive-RAG~\citep{adaptiverag2024} routes queries by predicted
difficulty, while Search-R1~\citep{searchr12025} and
R1-Searcher~\citep{r1searcher2025} train the controller with
outcome-supervised RL on top of the ReAct~\citep{react2023} loop.
Cost-aware variants penalize retrieval effort
through a bandit reward~\citep{tang2025mbarag} or a cost-aware
advantage~\citep{hashemi2025costaware}, or route each hop to the
cheapest adequate model~\citep{ding2026ragdiet}; concurrent
AnySearch~\citep{sun2026anysearch} trains one policy across per-query
search-call budgets, and token budgets for reasoning length hold within
one response~\citep{aggarwal2025l1, muennighoff2025s1, han2025tale}.
ORACLE's budget is instead an average over queries in cost units
(Table~\ref{tab:related-comparison}). LLM tutors are studied mainly for
pedagogy~\citep{kasneci2023chatgpt, mathdial2023}; ORACLE addresses
their serving cost.

\BfPara{Offline RL and Constrained Decision \mbox{Making}} Offline
RL~\citep{levine2020offline} learns from static logs without
environment interaction, which fits agentic RAG since online rollouts
require the retriever and the generator at every policy update.
IQL~\citep{iql2022} uses expectile regression
and advantage-weighted policy extraction~\citep{peng2019awr}, and
ILQL~\citep{snell2023ilql} extends it to LLM generation. Constraint
satisfaction in sequential decision making has been handled along
two lines. RCPO~\citep{rcpo2019} and
PID-Lagrangian~\citep{pidlagrangian2020} update multipliers during
training, PID-Lagrangian's integral term accumulating violation as
ORACLE's queue does at deployment, and CPO~\citep{cpo2017} constrains
trust-region policy updates.
Lyapunov optimization~\citep{neely2010} instead derives
the dual variable from a virtual queue with drift-plus-penalty bounds,
and Lyapunov-based safe RL~\citep{chow2018lyapunov} keeps each policy
update feasible; ORACLE borrows only the queue and the reward form.
Updating a dual price from realized spend at serving time is standard
in online allocation and budget pacing~\citep{agrawal2015fast,
balseiro2020dual}; ORACLE applies it to an offline-learned RAG policy
whose state carries the price.
Putting the remaining budget into the state is how Saut\'e
RL~\citep{sootla2022saute} and budgeted RL~\citep{carrara2019budgeted}
let one policy serve many budgets, weight-conditioned multi-objective
RL~\citep{abels2019dynamic} sweeps a frontier from one network, and
offline and online constraint-conditioned policies serve several cost
thresholds from one checkpoint~\citep{liu2023cdt, yao2023ccpo}. These
accept cost thresholds at deployment but bound expected cost per
episode; ORACLE instead feeds realized overrun across queries back into
its multiplier.

\section{ORACLE}
\label{sec:method}

Figure~\ref{fig:workflow} depicts the two phases of ORACLE. One policy
is recovered offline by IQL; at deployment the operator fixes the
budget once, and the policy reads its queue and budget at every step.

\subsection{Agentic Tutoring under a Cost Budget}
\label{sec:method-mdp}

\BfPara{Setup} An LLM tutor serving a single course faces a
stream of student queries over a semester. Each query is
answered by a trajectory of \textsc{Retrieve}, \textsc{Refine},
and \textsc{Answer} actions until the agent commits a response.
\textsc{Retrieve} queries the course-materials index and prefills the
retrieved chunks into context. \textsc{Refine} reworks the evidence
already in context without retrieving, and a nonempty output replaces
the raw chunks; it is charged only for the tokens it generates.
\textsc{Answer} commits a final response and terminates the
trajectory. The open-vocabulary
argument of each action is produced by a frozen
Mistral-Small-24B-Instruct backbone~\citep{mistralsmall2025} refined
with low-rank adaptation (LoRA) adapters~\citep{lora2022} trained by supervised
fine-tuning (SFT)~\citep{ouyang2022instruct} and direct preference
optimization (DPO)~\citep{dpo2023}. The policy controls only the action
\emph{type}, so that training and deployment share the same
generation behavior.

\BfPara{Objective} The tutor should answer as well as it can while
keeping its long-run spending inside the operator's budget. Let
$R_{\rm qual}(\tau_i)$ denote the terminal quality of the trajectory
$\tau_i$ that answers query $i$, and $\bar C_i$ that query's total
cost normalized by the median per-query cost $c_{\rm med}$
of Section~\ref{sec:method-lyapunov}. The tutor then faces a constrained problem,
which the queue of Section~\ref{sec:method-lyapunov} tracks rather than solves,
\begin{align}
\max_{\pi}\quad & \liminf_{N\to\infty}\frac1N\sum_{i=0}^{N-1}\nolimits
\mathbb{E}_{\pi}\big[R_{\rm qual}(\tau_i)\big]
\label{eq:objective} \\
\text{s.t.}\quad & \limsup_{N\to\infty}\frac1N\sum_{i=0}^{N-1}\nolimits
\mathbb{E}_{\pi}\big[\bar C_i\big] \;\le\; \bar B.
\label{eq:constraint}
\end{align}

\BfPara{Budget enters through the queue} A course operator sets
$B^{\rm raw}>0$ once per term. Within a query, training holds $Q_i$ and
$\bar B$ fixed. Neither the reward nor the transition depends on
$\bar B$, which enters only through the range of initial queues paired
with it. We keep $\bar B$ in the state only as the operator's interface to the policy.

\BfPara{State, action, and policy} At step $t$ of query $i$ the augmented state collects the running
query state, the cost queue and the operator-set budget:
\begin{equation}
\tilde s_{i,t} \;=\; (s_{i,t},\, Q_i,\, \bar B),
\quad s_{i,t} = (x_i, y_{<t}, D_t),
\label{eq:state}
\end{equation}
where $x_i$ is the student query, $y_{<t}$ the reasoning history and
$D_t$ the retrieved evidence. The action
$a_{i,t} \in \{\textsc{Retrieve}, \textsc{Refine},
\textsc{Answer}\}$ is selected by
$\hat\pi(a \mid s_{i,t}, Q_i, \bar B)$, and $Q_i$ evolves once per
query (Section~\ref{sec:method-lyapunov}). Trajectory quality is a
terminal scalar $R_{\rm qual} = v \in [0,1]$, the GPT-4o
judge's Overall score, averaged over three passes, at the \textsc{Answer} step on a four-axis
rubric~\citep{geval2023, mtbench2023}, rescaled to $[0,1]$; the judge
sees no course materials, so $v$ measures perceived quality. It is zero
at earlier steps, and IQL~\citep{iql2022, snell2023ilql} propagates
it without step-level labels.

\subsection{Virtual-Queue Cost Feedback}
\label{sec:method-lyapunov}

\BfPara{Cost and virtual queue} Each action incurs a raw step
cost combining generated tokens and retrieval calls. We normalize
it by the median per-query cost $c_{\rm med}$:
$c_{i,t}^{\rm raw} = c_{\rm tok}\, n_{\rm tok}(a_{i,t}) + c_{\rm ret}\,
\mbox{$\mathbf{1}[a_{i,t} = \textsc{Retrieve}]$}$, $\bar c_{i,t} = c_{i,t}^{\rm
raw}/c_{\rm med}$, $\bar C_i = \sum_t \bar c_{i,t}$, and $\bar B = B^{\rm raw}/c_{\rm med}$.
We set $c_{\rm tok} = 1$ per generated token and $c_{\rm ret} = 30$
per retrieval call, calibrated to wall-clock measurements on the H200
serving stack of Section~\ref{sec:eval-setup} as
Appendix~\ref{app:repro} details; the proxy excludes running-context
prefill and controller inference.

To carry cost pressure from one query to the next we borrow the
\emph{virtual queue}, the device Lyapunov optimization uses to derive
its dual variable~\citep{neely2010}, which grows after overspending and
shrinks after underspending but never below zero. We attach one such queue $Q_i$ to the
state,
\begin{equation}
Q_{i+1} \;=\; \max\!\big(Q_i + \bar C_i - \bar B,\ 0\big),
\quad Q_0 = 0.
\label{eq:queue}
\end{equation}
The queue is reflected at zero, so it only lowers spending; a budget
above the policy's unpenalized spend does not bind, and
Section~\ref{sec:eval-pareto} tests a two-sided variant that needs
negative-queue replays and a signed encoding. Reported costs
use the raw unit $c_{i,t}^{\rm raw}$.

\BfPara{Drift-plus-penalty reward} The per-step training reward
couples quality and cost through the queue,
\begin{equation}
\tilde r_{i,t} \;=\; V \cdot R_{\rm qual}(s_{i,t}, a_{i,t})
            \;-\; Q_i \cdot \bar c_{i,t},
\label{eq:dpp}
\end{equation}
where $R_{\rm qual}(s_{i,t}, a_{i,t})$ is $v$ at \textsc{Answer} and
zero otherwise. Dividing by $V$ recovers a Lagrangian form $R_{\rm qual} - (Q_i /
V)\, \bar c_{i,t}$ with effective cost weight
$\lambda_i = Q_i / V$, which rises and falls with the queue and is read afresh at
every step. $V$ is a fixed design choice, set once during training; in
drift-plus-penalty control a larger $V$ favors the objective and a
smaller one a tighter queue. With $V{=}0.1$ the two terms are equal at
$Q_i=0.1v/\bar C_i$, about $0.05$--$0.07$ for a typical query, so the cost term
dominates on nearly every replay.

\BfPara{What the queue does} With $\lambda_i=Q_i/V$,
Equation~\ref{eq:queue} is the integral (dual-ascent) update
$\lambda_{i+1}=\max\{\lambda_i+(\bar C_i-\bar B)/V,0\}$ with gain $1/V$.
We take it from Lyapunov
optimization~\citep{neely2010} without its bounds
(Appendix~\ref{app:alg}).

\subsection{Offline Learning and Deployment}
\label{sec:method-offline}

\BfPara{Joint budget and queue augmentation} The logs, a byproduct of
the deployment that spares IQL new rollouts, come from one
rule-based tutor under one serving configuration, so they cover only a
narrow slice of $(Q_i, \bar B)$ combinations. For each
trajectory we therefore draw $K=10$ independent budget-queue initial
pairs $(\bar B^{(k)}, Q_0^{(k)})$ with
\begin{equation}
\begin{aligned}
\bar B^{(k)} &\sim \mathrm{LogUniform}[\bar B_{\min},\, \bar B_{\max}], \\
Q_0^{(k)} &\sim \mathrm{Unif}\!\left[0,\, \eta \bar B^{(k)}\right],
\end{aligned}
\label{eq:aug}
\end{equation}
and replay the trajectory with that pair held fixed, relabeling the
rewards of Equation~\ref{eq:dpp} and ending each replay at the query
boundary, with $\eta=10$. Replays therefore teach how a queue level
prices a step; Equation~\ref{eq:queue} supplies the cross-query dynamics
at deployment. Relabeling adds no outcomes for alternative actions, so
lower-cost decisions rely on generalization across logged states.
Because the support of $Q_0$ scales with $\bar B$, the tightest budgets,
whose queues grow fastest at deployment, receive the least coverage. We fixed
$[\bar B_{\min}, \bar B_{\max}] = [0.576, 3.057]$ before training, around
the four budgets planned for Section~\ref{sec:eval}, which it contains
with a $2$--$4\%$ margin; the later-added budgets $500$--$600$ lie inside
it.

\BfPara{Implicit Q-learning} On the augmented dataset we train IQL
with three jointly fit networks. A value
network $\mathcal{V}_\psi(\tilde s)$ is fit by expectile regression at
expectile $0.7$. An action-value network
$\mathcal{Q}_\theta(\tilde s, a)$ is fit against
$\tilde r + \gamma \mathcal{V}_\psi(\tilde s')$ at discount
$\gamma = 0.99$, with no bootstrap past the query boundary. The policy
$\hat\pi_\phi(a \mid s, Q, \bar B)$ is extracted by advantage-weighted
regression (AWR) at inverse temperature $\beta = 3.0$;
Appendix~\ref{app:protocol} varies $V$ and $\eta$.

\BfPara{Deployment} At serving time the operator fixes
$B^{\rm raw}$ once for the term and the queue starts at $Q_0 = 0$. At
every step the policy samples
$a_{i,t} \sim \hat\pi_\phi(\cdot \mid s_{i,t}, Q_i, \bar B)$; the queue
updates once per query via Equation~\ref{eq:queue} and persists across
the term, so overrun on a hard early query raises $\lambda_i$ for later
ones (Algorithm~\ref{alg:oracle-inference}, Appendix~\ref{app:alg}).

\section{Experiments}
\label{sec:eval}

We test budget tracking, also under shift, quality and grounded
completeness at comparable cost, and a public replication; ORACLE served
live only in the final two-day study.

\subsection{Experimental Setup}
\label{sec:eval-setup}

\BfPara{Deployment corpus} Evaluation uses the query stream of a
one-semester introductory programming course, taught in Korean, that
served roughly $1{,}500$ undergraduates. The course logged $2{,}608$
student queries across the seven categories of
Table~\ref{tab:query_types}. After discarding aborted sessions and
administrative requests that the course materials cannot answer,
$2{,}018$ completed trajectories remain. IQL trains on $1{,}718$ of
them, and the $N{=}300$ evaluation queries below are held out from every
controller's training. The adapters were trained on the previous
offering's material. Of the held-out queries, $118$ come from
students without training queries and $11$ have a training
near-duplicate; neither changes the ranking or costs
(Appendix~\ref{app:repro}).

\BfPara{Index and retrieval} Retrieval is served by a $310$-chunk
dense index built from the official lecture slides, assignment
specifications and course syllabus. Each chunk holds roughly $500$
tokens, and every controller uses the deployment's frozen, mean-pooled,
English-trained BGE-base-en-v1.5 encoder~\citep{bge2023} on the Korean
text. Each \textsc{Retrieve} returns the top-$3$
chunks, and trajectories are capped at five reasoning steps. On $100$
checked deployment queries the top-$3$ chunks held the needed fact for
$61$ (Appendix~\ref{app:repro}). Every method shares the backbone
and adapters of Section~\ref{sec:method-mdp}, served on one NVIDIA H200
GPU under vLLM~\citep{vllm2023}.

\BfPara{Baselines} We compare three classroom controllers adapted from
\emph{Search-R1}~\citep{searchr12025}, \emph{Adaptive-RAG}~\citep{adaptiverag2024}
and \emph{CRAG}~\citep{crag2024}. They use outcome-supervised proximal
policy optimization (PPO)~\citep{ppo2017}, routing by logged retrieval
counts, and index-only confidence-gated re-retrieval, respectively. All
share the backbone and three-action interface, none is cost-tuned in
Table~\ref{tab:geval}, Section~\ref{sec:eval-pareto} adds cost-tuned
versions, and Appendix~\ref{app:protocol} specifies every adaptation and its hyperparameters.

\begin{table}[t]
\centering
\scriptsize
\tabsetup
\renewcommand{\arraystretch}{1.1}
\setlength{\tabcolsep}{1.7pt}
\begin{tabular}{@{}l I cccc I c@{}}
\toprule
\textbf{Method} & \textbf{Help.} & \textbf{Comp.} & \textbf{Conc.} & \textbf{Overall} & \textbf{Cost}\,$\downarrow$ \\
\midrule
Search-R1    & 3.82\textpm.08 & 4.05\textpm.06 & 3.91\textpm.09 & 3.55\textpm.07 & 1324\sd{22} \\
Adaptive-RAG & \underline{3.95}\textpm.06 & \textbf{4.12}\textpm.07 & \underline{4.02}\textpm.08 & \underline{3.63}\textpm.05 & \underline{1018}\sd{17} \\
CRAG         & 3.88\textpm.09 & \underline{4.08}\textpm.07 & 3.97\textpm.08 & 3.59\textpm.06 & 1197\sd{19} \\
\midrule
\textbf{ORACLE} & \textbf{4.02}\textpm.05 & 3.98\textpm.08 & \textbf{4.18}\textpm.07 & \textbf{3.71}\textpm.06 & \textbf{626}\sd{14} \\
\midrule
Deployed tutor & 3.69 & 3.80 & 3.88 & 3.41 & 512\sd{18} \\
\bottomrule
\end{tabular}
\caption{G-Eval quality ($0$--$5$) and average per-query
cost on $N{=}300$ held-out queries at $B_{\rm default}{=}700$
(mean$\pm$std over five training seeds at one decoding seed; CRAG's std
is over five decoding seeds, and ORACLE's over five decoding seeds is
$.03$; cost: per-query bootstrap standard error).
Deployed tutor: its logged responses to the same held-out queries (one
run). \textbf{Bold}/\underline{underline}: best/second among the four
controllers; Table~\ref{tab:crossjudge} gives win rates.}
\label{tab:geval}
\end{table}

\BfPara{Metrics and judge} Following LLM-as-a-judge
practice~\citep{geval2023, mtbench2023}, a rubric-based GPT-4o judge in
the G-Eval style scores each response from $0$ to $5$ on
\emph{Helpfulness}, \emph{Comprehensiveness}, \emph{Conciseness}, and
an \emph{Overall} preference. The judge sees only the query and the
response, so its scores measure perceived response quality, not
verified course correctness; Table~\ref{tab:geval} reports all four
axes.
We run the rubric three times at
temperature $0$ and average; inter-pass agreement is high (ordinal
$\alpha = 0.81$ on Overall~\citep{krippendorff2004}). Because the same
rubric supplies ORACLE's terminal reward and Search-R1's outcome reward,
Table~\ref{tab:geval} measures how well each controller satisfies it;
Claude and Gemini rescorings return the same four-system ranking
(Appendix~\ref{app:crossjudge}), and the teaching-assistant audit of
Section~\ref{sec:eval-quality} is the check no judge model scores. The
held-out queries follow the category shares of
Table~\ref{tab:query_types}.

\BfPara{Human study} Over the final two days of the term, $30$ students
compared pairs of systems on their own live queries, blind and in random
order, with ORACLE at $700$ (seed $0$); $684$ of $712$ judgments remain
after session-level attention checks (Appendix~\ref{app:ethics}).
ORACLE wins $44\%$ of its appearances and Adaptive-RAG $41\%$
(Table~\ref{tab:human}; clustered interval $[-7, 13]$),
with no clear preference.

\BfPara{Implementation} The training split's median per-query cost
is $c_{\rm med}\approx 435$ raw units. For the operating points we
evaluate one checkpoint per seed at
$B_{\rm tight}{=}260$, $B_{\rm low}{=}450$,
$B_{\rm default}{=}700$ and $B_{\rm loose}{=}1300$ raw units per
query (the policy sees $\bar B = B^{\rm raw}/c_{\rm med}$). Other
results use $B_{\rm default}$.

\subsection{Response Quality}
\label{sec:eval-quality}

\BfPara{LLM-as-a-judge evaluation} In Table~\ref{tab:geval} ORACLE
reaches a mean Overall of $3.71$\textpm.06 against $3.63$\textpm.05 for
the strongest baseline, Adaptive-RAG. The paired-bootstrap interval for
the $+0.08$ difference, $[-0.02, 0.18]$, includes zero, as do the Claude
and Gemini intervals (Appendix~\ref{app:crossjudge}), and treats queries
as independent despite the queue. All three judges give ORACLE the highest Conciseness and the lowest
Comprehensiveness of the four systems, and the Overall lead sits in the
assignment, post-hoc, scheduling and attendance queries
(Table~\ref{tab:by-type}). Its answers average $241$ versus $352$ tokens; adjusting for
this leaves $+0.06$ (Appendix~\ref{app:stats}).

\BfPara{Perceived quality and proxy cost} ORACLE spends $626$ raw units
per query, $38.5\%$ below Adaptive-RAG and $52.7\%$ below Search-R1, with
no detectable Overall difference from Adaptive-RAG; neither takes a cost
signal. Measured end-to-end time, which adds running-context prefill,
state encoding and controller inference, is $9.6$\,s per query
against $16.1$\,s for Adaptive-RAG and tracks the proxy (per-query
Pearson $r{=}0.96$; Appendix~\ref{app:repro}); generated tokens
make up $378$ of the $392$-unit difference (Table~\ref{tab:pareto},
Appendix~\ref{app:stats}), so most of the saving comes from shorter generation
rather than fewer retrievals.

\begin{table}[t]
\centering
\scriptsize
\tabsetup
\renewcommand{\arraystretch}{1.1}
\setlength{\tabcolsep}{3.5pt}
\begin{tabular}{@{}l I cc I c I cc@{}}
\toprule
\textbf{Budget} & \textbf{Overall} & \textbf{Cost}\,$\downarrow$ & \textbf{Viol.} & \textbf{\#Retr.} & \textbf{\#Ref.} \\
\midrule
$B_{\rm loose}$          & 3.78\textpm.07 & 974\sd{18} & 0 & 2.95\sd{.08} & 0.62\textpm.06 \\
$B_{\rm default}$        & 3.71\textpm.06 & 626\sd{14} & 0 & 1.94\sd{.07} & 1.46\textpm.07 \\
$600$                    & 3.68\textpm.06 & 588\sd{13} & 0 & 1.80\sd{.07} & 1.57\textpm.07 \\
$550$                    & 3.66\textpm.06 & 541\sd{13} & 0 & 1.62\sd{.06} & 1.72\textpm.07 \\
$500$                    & 3.63\textpm.06 & 494\sd{12} & 0 & 1.45\sd{.06} & 1.86\textpm.08 \\
$B_{\rm low}$            & 3.60\textpm.06 & 456\sd{12} & 6 & 1.31\sd{.06} & 1.98\textpm.08 \\
$B_{\rm tight}$          & 3.45\textpm.08 & 398\sd{11} & 138 & 0.88\sd{.05} & 2.43\textpm.09 \\
\bottomrule
\end{tabular}
\caption{One ORACLE checkpoint per seed across seven operator budgets
($N{=}300$; quality and action counts: mean$\pm$std over five runs;
cost: per-query bootstrap standard error). Budget and cost are per
query; Viol.: overrun of the mean cost, $\max(\text{Cost}-B^{\rm raw},0)$.
Budgets of $500$ and below lie under the logged mean cost, $505$
($512$ on these queries).}
\label{tab:pareto}
\end{table}

\BfPara{Grounded completeness} Two teaching assistants, blind to system,
listed the required course facts of each held-out query and labeled the
seed-$0$ responses of seven system--budget configurations (Cohen's
$\kappa{=}0.78$; Appendix~\ref{app:ethics}). ORACLE answers
$57.0\%$ of queries completely, against $58.3\%$ for Adaptive-RAG
(difference $-1.3$ points, $[-5.8, 3.2]$) and $52.0\%$
and $53.3\%$ for the costlier cost-matched route and Search-R1 at
$\lambda{=}0.3$ ($+5.0$, $[0.6, 9.4]$; $+3.7$,
$[-0.8, 8.2]$). Incomplete answers number $96$ against $95$, so the audit
does not trace the judges' Comprehensiveness gap to omitted course
facts. On the $108$ queries carrying the ungrounded lead, completeness is
$50.9\%$ against $52.8\%$; on the $84$ of them that ask
assignment, scheduling or attendance facts, a judge given the course
chunks behind each required fact cuts the lead from $+0.24$ to
$+0.03$ ($[-0.11, 0.17]$), so it reflects form more than
facts. Completeness falls with the budget, to $51.7\%$ at $450$,
below Adaptive-RAG ($[-11.6, -1.8]$), and to $47.7\%$ at
$260$; at $450$ the judged lead of $0.19$ over the logging tutor is one
point of completeness ($50.7\%$).

\begin{figure}[t]
\centering
\includegraphics[scale=0.62,trim=0 -3pt 0 0]{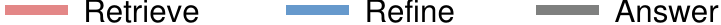}\\
\includegraphics[width=1.00\linewidth]{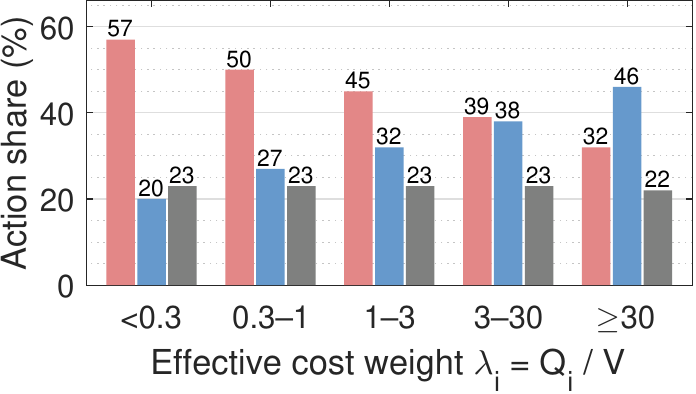}
\caption{Per-step action shares of one seed over full-stream replays at
the four budgets, binned by the effective cost weight $\lambda_i = Q_i/V$.}
\label{fig:adaptive_action}
\end{figure}

\BfPara{Action shares along the queue} Across the cost-weight bins of
Figure~\ref{fig:adaptive_action}, which pool steps from different budgets
and queries and so show association only, \textsc{Retrieve} falls from
$57\%$ to $32\%$ and \textsc{Refine} rises from $20\%$ to $46\%$.

\subsection{Operator-Side Cost Control}
\label{sec:eval-pareto}

\begin{figure}[t!]
    \centering
    \includegraphics[scale=0.65,trim=0 -3pt 0 0]{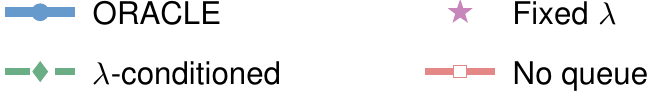}\\
    \includegraphics[width=1.00\linewidth]{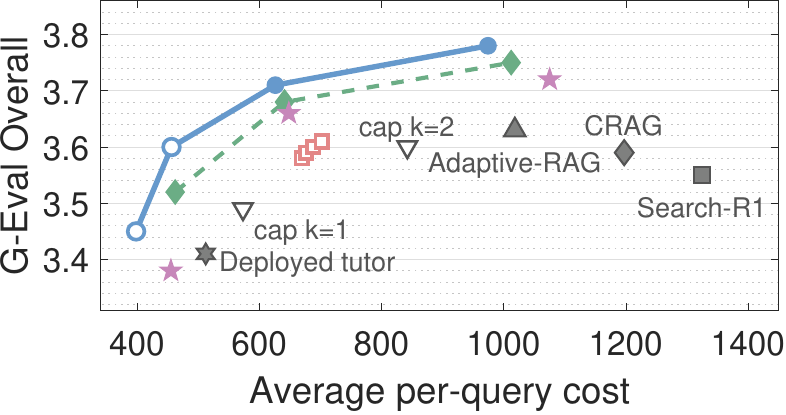}
    \caption{Quality--cost points of one ORACLE checkpoint per seed at
four budgets (open markers: overrun budgets). Baselines are single
configurations, each fixed-$\lambda$ star is a separate policy, the
$\lambda$-conditioned policy (without feedback) is one policy, No queue is swept over the
budgets, and segments connect measured points; Tables~\ref{tab:pareto}
and~\ref{tab:ablation} add the rest.}
    \label{fig:pareto}
\end{figure}

\BfPara{Measured operating points} Table~\ref{tab:pareto} and
Figure~\ref{fig:pareto} report separate $300$-query streams from $Q_0{=}0$,
using one checkpoint per seed. Mean
cost stays under five tested budgets from $500$ to $1{,}300$ units,
$500$ in four of five seeds and the others in all five ($450$ in
two), without per-budget weight calibration; $500$ lies below the
tutor's mean spend. Spending responds between $500$ and $700$;
$1{,}300$ does not bind: $98\%$ of its $2{,}018$-query replay steps have
$Q_i<0.03$. At $700$, ORACLE spends $626$ because the
reflected queue only lowers spending. A two-sided queue meets the same
budgets and spends $689$ at $700$ for $3.74$ Overall
(Table~\ref{tab:ablation}), so it suits an operator who wants spending
near the budget. At $450$ ORACLE overruns by $6$ units
($1.3\%$) yet beats the tutor in quality and cost ($3.60$ at $456$ against
$3.41$ at $512$); $260$ is overrun by $138$ ($53\%$).
Figure~\ref{fig:adaptive_queue} traces the queue over $1{,}000$ queries.

\BfPara{What sets the lowest cost} The lowest observed cost is $398$
units, and $387$ with a queue range $Q_0\sim\mathrm{Unif}[0,100]$
that covers the $260$-unit queue; only $9\%$ of logged trajectories
answer before step four. Adding forced early answers until $20\%$ and $31\%$ of trajectories answer before
step four lowers it to $351$ and $314$ units and meets $B_{\rm low}$ at both
levels ($447$ and $438$) within $0.01$ Overall at $700$; adding
as many resampled full-length trajectories leaves it at $397$, so
example count alone does not explain the reduction. $260$ stays out of
reach.

\BfPara{Feedback switched on and off} The matched checkpoint, the
$\lambda$-conditioned policy trained with ORACLE's reward scale and
weight range, runs either with the feedback update or with a constant
multiplier calibrated per budget on $200$ training queries, the static
map; both use identical weights and training data. On the held-out
stream both meet $600$ and $700$, as ORACLE does, and the static map
alone also meets $450$ ($448$ against $456$).
Shifts separate them: the held-out queries drawn with replacement at
the category mix of the four assignment-deadline weeks, and a later-term
split that trains every controller on weeks $1$--$10$ and evaluates on
the $241$ later queries of students absent before week $11$. Under
both, the static map overruns $600$ and $700$ by $8$--$9\%$ in
every seed, while the same weights with feedback, like ORACLE, keep the
mean under both ($3$ to $5$ of five seeds) at Overall within
$0.02$. A $91\%$ margin chosen on the deadline mix covers the later-term
split but overruns an exam-week mix by $4\%$, where ORACLE stays
under both (Table~\ref{tab:shift}). Under both shifts ORACLE still
overruns $500$ by $1$--$2\%$ and $450$ by $5\%$, where the
static map overruns them by $10$--$11\%$
(Table~\ref{tab:app_shift}).

\BfPara{Alternative cost controls} Table~\ref{tab:ablation} compares
ORACLE with twelve other controls defined in Appendix~\ref{app:protocol}.
Dropping $\bar B$ moves no point by more than $0.01$ Overall, hiding the
queue fixes cost near $669$--$702$, and return-weighted behavior cloning
(BC) scores $0.03$--$0.04$ lower; the non-learned retrieval
caps of Table~\ref{tab:app_alternatives} sit $0.15$ to $0.18$ below
ORACLE's curve at their costs. The unmatched fixed-$\lambda$ and
$\lambda$-conditioned policies score $0.03$ to $0.22$ lower at nearby
costs; they differ from ORACLE in reward scale, ten times larger at
equal multiplier, and in multiplier coverage, capped at $3$. Matching
both yields points within $0.01$ Overall and $6$ units, inside
one seed standard deviation, so the queue is one parameterization of a
weight-conditioned policy and the serving-time update is what ORACLE
adds; this does not separate scale from coverage. Against Search-R1 with its cost penalty tuned per budget
by the same calibration rule, ORACLE has higher Overall by $0.18$ at
$600$ and $700$ at lower cost and by $0.22$ at $450$ for $4$ more
units, and by $0.18$ over the route calibrated to ORACLE's training
cost (Appendix~\ref{app:stats}).

\begin{table}[t]
\centering
\scriptsize
\tabsetup
\renewcommand{\arraystretch}{1.1}
\setlength{\tabcolsep}{5pt}
\setlength{\tabcolsep}{2.6pt}
\begin{tabular}{@{}l I cccc@{}}
\toprule
\textbf{Budget} & $B_{\rm tight}$ & $B_{\rm low}$ & $B_{\rm default}$ & $B_{\rm loose}$ \\
\midrule
\textbf{ORACLE} & 3.45/398 & 3.60/456 & 3.71/626 & 3.78/974 \\
Queue only & 3.44/401 & 3.59/461 & 3.70/633 & 3.77/981 \\
No queue & 3.58/669 & 3.59/676 & 3.60/688 & 3.61/702 \\
$\lambda$-cond.\ + feedback & 3.42/441 & 3.53/471 & 3.68/652 & 3.76/1143 \\
\quad matched + feedback & 3.44/404 & 3.59/459 & 3.70/630 & 3.77/978 \\
Wide support & 3.43/387 & 3.59/452 & 3.70/629 & 3.77/979 \\
Two-sided queue & 3.45/399 & 3.60/456 & 3.74/689 & 3.80/1187 \\
Return-weighted BC & 3.41/405 & 3.56/467 & 3.67/639 & 3.75/992 \\
Static, per budget & 3.43/392 & 3.59/447 & 3.70/671 & 3.78/985 \\
Search-R1 + cost, tuned & 3.27/412 & 3.38/452 & 3.53/694 & 3.55/1276 \\
\midrule
\textbf{Control} & $\lambda{=}1.0$ & $\lambda{=}0.3$ & $\lambda{=}0.1$ & \\
Fixed $\lambda$ (3 policies) & 3.38/455 & 3.66/648 & 3.72/1075 & \\
$\lambda$-cond.\ (1 policy) & 3.52/462 & 3.68/641 & 3.75/1012 & \\
Cost-matched route & 3.53/641 & & & \\
\bottomrule
\end{tabular}
\caption{Alternatives to the queue on the $N{=}300$ held-out queries:
Overall\,/\,cost, means over five runs (uncertainty in
Table~\ref{tab:app_alternatives}). The first block is swept over the
budgets, and the Control rows reuse its columns for $\lambda$; the
cost-matched route has one setting. Search-R1 + cost uses three runs;
its untuned weights and the caps on Adaptive-RAG are in
Table~\ref{tab:app_alternatives}.}
\label{tab:ablation}
\end{table}

\begin{table}[t]
\centering
\scriptsize
\tabsetup
\renewcommand{\arraystretch}{1.1}
\setlength{\tabcolsep}{1.5pt}
\begin{tabular}{@{}l I cc I cc I cc I cc@{}}
\toprule
 & \multicolumn{2}{c I}{\textbf{Held-out}} & \multicolumn{2}{c I}{\textbf{Deadline}} & \multicolumn{2}{c I}{\textbf{Later term}} & \multicolumn{2}{c}{\textbf{Exam}} \\
\textbf{Control} & $600$ & $700$ & $600$ & $700$ & $600$ & $700$ & $600$ & $700$ \\
\midrule
ORACLE & 588 & 626 & 597 & 694 & 596 & 690 & 599 & 697 \\
Matched + fb & 591 & 630 & 598 & 693 & 597 & 691 & 599 & 696 \\
Static map & 593 & 668 & 650 & 757 & 656 & 765 & 684 & 798 \\
Static, $91\%$ & 540 & 608 & 593 & 690 & 597 & 694 & 622 & 726 \\
\bottomrule
\end{tabular}
\caption{Mean cost per query at budgets $600$ and $700$ under four
streams, means over five runs. Matched + feedback (fb) and Static map
share identical weights; Static, $91\%$ is calibrated to $91\%$ of each
budget. Table~\ref{tab:app_shift} adds $450$, $500$ and Overall.}
\label{tab:shift}
\end{table}

\subsection{Replications}
\label{sec:eval-hotpot}

\begin{table}[t]
\centering
\scriptsize
\tabsetup
\renewcommand{\arraystretch}{1.1}
\setlength{\tabcolsep}{2.6pt}
\begin{tabular}{@{}l I cccc@{}}
\toprule
\textbf{Budget} & $336$ & $577$ & $902$ & $1{,}674$ \\
\midrule
\textbf{ORACLE} & .508/402 & .552/569 & .574/871 & .583/1089 \\
Matched + feedback & .506/409 & .551/574 & .573/879 & .581/1094 \\
No queue & .554/731 & .556/738 & .557/744 & .559/751 \\
\midrule
\textbf{Baseline} & Rule & CRAG & A-RAG & S-R1 \\
F1\,/\,cost & .497/621 & .539/1047 & .552/968 & .571/1192 \\
S-R1 + cost & .553/884 & & & \\
\bottomrule
\end{tabular}
\caption{HotpotQA replication on $1{,}000$ development questions: answer
F1\,/\,mean cost in raw units, means over five runs (three for the
Search-R1 rows). Rule: the logging policy (one run); S-R1 + cost: Search-R1 with a
cost penalty at $\lambda{=}0.3$.}
\label{tab:hotpot}
\end{table}

\BfPara{HotpotQA setup} We rebuilt the pipeline on the open-domain setting of
HotpotQA~\citep{yang2018hotpotqa}. The tutor's rule, without the course
adapters, logged $6{,}000$ training questions over the 2017
Wikipedia abstracts, and ORACLE was trained on them with answer F1 as
$R_{\rm qual}$ and unchanged hyperparameters (Appendix~\ref{app:hotpot}).
The release cannot recompute the classroom numbers
(Appendix~\ref{app:provenance}), but it includes the logs, rewards and
checkpoints behind Table~\ref{tab:hotpot}.

\BfPara{HotpotQA results} On $1{,}000$ development questions
(Table~\ref{tab:hotpot}), one checkpoint per seed meets $577$, $902$ and
$1{,}674$ units, $577$ below the logging rule's $621$ on these
questions, and overruns
$336$ by $66$ ($20\%$); its logs answer before step four in
$31\%$ of trajectories, and its lowest cost, $0.72\,c_{\rm med}$,
matches the classroom's with $31\%$ early answers. At $902$ units ORACLE's F1 differs from Search-R1's by
$+0.003$ ($[-0.012, 0.018]$) at $26.9\%$ lower cost
and exceeds the cost-penalized Search-R1 at matched cost by
$0.021$ ($[0.006, 0.036]$). On a bridge-only stream the static map overruns
$577$ and $902$ by $7\%$, while ORACLE overruns $577$ by
$4$ units and meets $902$ ($897$), as in the classroom.

\BfPara{Korean-capable retriever} With BGE-M3~\citep{chen2024bgem3}
($79$ of $100$ needed facts retrieved), the classroom saving and
compliance at $500$ and $600$ persist (Appendix~\ref{app:protocol}).

\section{Conclusion}
\label{sec:conclusion}
In this paper, we have developed ORACLE, an offline agentic RAG
controller whose cost weight is integrated from realized overrun at
deployment. On held-out streams, one checkpoint per seed has kept the
five-seed mean cost under five classroom and three HotpotQA budgets. Under a
later-term shift, the update that ORACLE adds to a weight-conditioned
policy has held $600$ and $700$, which a calibrated constant weight overran.
At $600$ and $700$ ORACLE has exceeded a per-budget tuned Search-R1 in
judged quality at lower cost, while its audited completeness has
trailed the strongest cost-blind baseline, by $6.7$ points at $450$.

\section*{Limitations}

\BfPara{Evidence from one deployment} The mechanism of
Section~\ref{sec:method} is
written in terms of cost, budget and queue state.
Appendix~\ref{app:porting} names the three inputs a domain
re-measures, the cost unit, the index and the quality signal, on top of
the generation pipeline it keeps. The evidence, by contrast,
comes from a single introductory programming course at one institution
over one semester, with one public replication on HotpotQA, so the
classroom magnitudes are one deployment's numbers rather than a
benchmark result. Two quantities in particular
should be expected to move. The query mix of
Table~\ref{tab:query_types} is a property of
this course. A mathematics or a writing course would shift the balance
between conceptual, debugging and administrative queries, and with it
the headroom a cost-aware policy has. And the size of the saving depends
on the ratio $c_{\rm ret}/c_{\rm tok}{=}30$ of this serving stack. We evaluate per-query serving cost, not capacity under
concurrent load, arrival rates, or a fixed semester spending cap. Retrieval used the English-trained encoder of the deployment
on Korean text, which may affect controllers with different retrieval
rates differently, and it was mean-pooled although BGE was trained
with CLS pooling. The top-3 chunks held the needed fact for
$61$ of $100$ checked deployment queries (Appendix~\ref{app:repro}),
so part of the saving may reflect low-value retrievals rather than the
controller; the Korean-capable retriever of Section~\ref{sec:eval-hotpot}
raises that count to $79$. At this
course's volume the saving against Adaptive-RAG extrapolates to about
$4$ H200-hours per term (Appendix~\ref{app:repro}); the budget interface targets per-query
serving cost, which scales with courses and concurrency.

\BfPara{Scope of transfer evaluation} The
claim this paper supports is that an offline-learned agentic RAG policy
whose cost weight is updated from realized spend at serving time holds
average budgets from one checkpoint, from $500$ units up on held-out
queries and at $600$ and $700$ under a query-mix shift,
demonstrated on one classroom workload and on HotpotQA.
Whether the same result holds on tool-using assistants or enterprise
search is not established by these experiments. What the construction
requires of such a workload is narrow, an action set with a genuine
cost spread, a cost unit, and a quality signal. The next measurement is
a second logged deployment in a new course.

\BfPara{Quality assessment with model judges} Deployment queries have
no gold answer. The three LLM judges assess perceived response quality,
and the $30$-student study shows no clear preference; neither
establishes that course correctness holds as the budget decreases. The GPT-4o judge is ORACLE's
training reward, and the students come from the cohort the
system served, so neither is independent of the deployment.
Appendix~\ref{app:crossjudge} addresses the first concern by
replicating under two further judge families, but not the
second.

\BfPara{The judge does not verify course facts} The rubric prompt
of Figure~\ref{fig:prompt-judge} passes the judge the student
query and the system response and nothing else. Course-specific
factual accuracy sits outside what the score measures.
A confidently worded but wrong exam date or attendance threshold
reaches the rubric as a well-formed answer. The categories where this
bites hardest are course scheduling and attendance, $168$ of the
$2{,}608$ deployment queries ($6.4\%$) and $19$ of the $300$ held-out
queries. The
human study does not close the gap, since students
were asked which response was more helpful rather than which was
correct. Appendix~\ref{app:provenance} measures retrieval for these
categories on stand-in queries, which establishes retrieval behavior,
not verified answers. The grounded audit of
Section~\ref{sec:eval-quality} covers one seed and three budgets; its
interval at $B_{\rm default}$ still lets completeness fall by $5.8$
points.

\BfPara{Budget compliance has a floor} Of the seven classroom budgets in
Table~\ref{tab:pareto}, ORACLE meets the five from $500$ to $1{,}300$
units; $B_{\rm low}$ overruns by $6$ units and $B_{\rm tight}$ by $138$, as
Section~\ref{sec:eval-pareto} reports. The experiments establish
sample-mean compliance on finite streams, not a guarantee, and do not
show that lower budgets are infeasible for the task. The early-answer
intervention lowers the floor with synthesized answers rather than
answers logged from students. The
reference checkpoint is exercised between its lowest observed mean
cost, $398$ units, and $974$ at $B_{\rm loose}$. Because the queue persists across
students, the quality a student receives depends on the cost of earlier
queries, and per-student variation in Overall is not reported. At
$B_{\rm loose}$ $98\%$ and at $B_{\rm default}$ $30\%$ of replayed
steps run at $Q_i<0.03$ ($\lambda_i<0.3$), a level $0.25\%$ of replays
start from, and the $\eta$ sweep covers $B_{\rm default}$ only. At
$B_{\rm tight}$ the queue also leaves the augmentation range, so that
shortfall mixes an unmet budget with extrapolation in
$Q_i$. The lowest budget met on average, $500$, lies just below the
deployed tutor's $512$, the order check covers five query orders, and the
switch test covers one sequence of three budgets, so longer streams and
repeated changes are untested.

\BfPara{The cost unit is stack-specific} The ratio
$c_{\rm ret}/c_{\rm tok} = 30$ is a wall-clock measurement on one
H200 under vLLM with a $310$-chunk index and top-$3$ retrieval.
A larger index, a reranking stage, a different GPU, or batched
serving moves it, and with it the cost of every action. Porting
ORACLE means recalibrating that ratio and the augmentation range
together; the policy is conditioned on normalized budgets, so a
stale ratio silently changes what a given $\bar B$ buys. The unit also
charges no prefill for the running context, so a stack without prefix
caching raises the cost of every step after the first, and it is not
end-to-end latency.

\BfPara{Scope of the action set} \textsc{Refine} is deliberately
narrow. It reworks the evidence and any working answer already in
context without retrieving and
without open-ended intermediate reasoning. It is charged only for the tokens it generates, which is what
makes the substitution the policy learns worth making. Agentic
frameworks whose intermediate steps carry heavy reasoning would
have a smaller gap between the two actions and less to gain from
reallocating between them. The saving also relies on the backbone
generating less over a shorter context, a property a different
backbone or generation pipeline need not share.

\BfPara{Reproduction is partial by construction} The release is an
executable specification rather than a reproduction of the experiments.
It excludes the course-materials chunks, which remain under the
original course license, regenerates the step-level action sequences,
carries stand-in text for three categories, and computes rewards from
a quality proxy instead of the original judge scores
(Appendix~\ref{app:provenance}). External users can run the stand-in
pipeline, the training code and the metrics, but cannot recompute the
classroom numbers from the artifact. The HotpotQA replication instead
releases its logged trajectories, rewards and checkpoints, so
Table~\ref{tab:hotpot} can be recomputed.

\BfPara{What the ablations do not test} The $\lambda$-conditioned
policy of Table~\ref{tab:ablation} and the retrieval cap of Table~\ref{tab:app_alternatives} are one
instance each. A $\lambda$-conditioned policy with a learned map from
budget to $\lambda$, or a cap tuned per category, could narrow the
gap. Apart from the matched variant, the variants differ in reward
scale, and No queue trains on a
queue-dependent reward it cannot observe, so these comparisons show
what each control delivers rather than isolating the causal
contribution of the queue. The token cap is applied only to
Adaptive-RAG, at two values below ORACLE's mean \textsc{Answer} length of
$241$ tokens, so it shortens the student-visible answer more than
ORACLE's own; a cap matched per action was not run, and only two
$\lambda$-conditioned policies receive the feedback update.

\BfPara{Controllers not compared} MBA-RAG and cost-aware retrieval-augmentation reasoning \citep{hashemi2025costaware} take a cost
penalty but no average budget, AnySearch takes a per-query call count,
and the constrained decision transformer \citep{liu2023cdt} bounds cost per episode; none was run here. The same integral
update could also drive a non-learned controller, such as the logging
rule's retrieval threshold or Adaptive-RAG's route threshold; we did not
run that comparison, which would show what the offline policy adds.

\section*{Ethical Considerations}

\BfPara{Deployment and consent} The tutor was deployed in a live
course, and the research use of its anonymized logs was approved at the
departmental and institutional level (approving unit withheld for
review). Students were told at the start of term that their anonymized
interactions could be used for research, and were given an opt-out with
no effect on grades or standing. The $30$-student preference study was
voluntary, separately consented, uncompensated, and withdrawable at any
time. Appendix~\ref{app:ethics} reproduces the consent screen together
with the full study protocol.

\BfPara{Data and release} Logs are de-identified before analysis or
release. Student identifiers, names and contact fields are removed, and
free text is screened for personal information. The released dataset
excludes the course-materials chunks, which remain under the original
course license. Appendix~\ref{app:licenses} lists the license of every
artifact used and released, and Appendix~\ref{app:provenance} states
which released rows come from the deployment log and which carry
stand-in text.

\BfPara{Risks} The system answers course questions, and a wrong answer
about a deadline or a grading rule can mislead a student. The judge of
Section~\ref{sec:eval-setup} scores whether a response reads as
helpful, not whether a course-specific fact inside it is correct. The
Limitations section names that gap and the categories where it bites
hardest. Hosted LLMs appear only as judges, scoring responses for
evaluation and supplying the terminal training reward, and no judge
model participates in generating the responses it scores. AI writing tools were used for surface language editing only, and
the research content is the authors' own throughout.

\bibliography{refs}

\ifwithappendix
\clearpage
\appendix
\setcounter{table}{0}
\setcounter{figure}{0}
\setcounter{equation}{0}
\renewcommand{\thetable}{S\arabic{table}}
\renewcommand{\thefigure}{S\arabic{figure}}
\renewcommand{\theequation}{S\arabic{equation}}
\newcolumntype{P}[1]{>{\raggedright\arraybackslash}p{#1}}
\tcbset{sharp corners, boxrule=0.5pt, colframe=black!70, colback=black!3,
  colbacktitle=black!70, coltitle=white, fonttitle=\bfseries\scriptsize,
  left=3pt, right=3pt, top=2pt, bottom=2pt, toptitle=1pt, bottomtitle=1pt,
  boxsep=1pt}

\section*{Appendices}

\BfPara{Roadmap} These appendices give the full protocol, the prompts, and
the statistical procedure that Section~\ref{sec:eval} defers.
Appendices~\ref{app:repro} and~\ref{app:protocol} form the reproducibility
record. These two appendices cover the architecture, hyperparameters, data
filtering, compute, and cost-unit calibration.
Appendix~\ref{app:alg} writes out the serving loop.
Appendix~\ref{app:provenance} describes the released files and names the
two parts of the deployment that the release cannot export.
Appendices~\ref{app:ethics} through~\ref{app:prompts} document the human
study, the artifact licenses, the statistical procedure, and the verbatim
rubric and agent prompts.
Appendix~\ref{app:porting} sets out what a second deployment has to supply
and what carries across unchanged.
Appendix~\ref{app:crossjudge} repeats the main evaluation with two further
judge families, and Appendix~\ref{app:hotpot} gives the HotpotQA protocol.
The Limitations section states what this evidence does not establish.

\section{Reproducibility Details}
\label{app:repro}

This appendix gives the model stack, the training settings, the evaluation
data, and the compute and cost calibration behind Section~\ref{sec:eval}.

\begin{table*}[t]
\centering
\scriptsize
\tabsetup
\renewcommand{\arraystretch}{1.1}
\begin{tabular*}{\textwidth}{@{\extracolsep{\fill}}lp{0.80\textwidth}@{}}
\toprule
\textbf{Item} & \textbf{Implementation in the reported runs} \\
\midrule
State vector & Mean-pooled BGE embeddings ($768$ each) of the running query, of the reasoning history (last $512$ tokens) and of the concatenated top-$3$ chunks of the latest \textsc{Retrieve} (first $512$ tokens); five scalars, $t/T$, the \textsc{Retrieve} and \textsc{Refine} counts so far over $T$, the running query cost $\sum_{t'<t}\bar c_{i,t'}$ and $\log\bar B$; four queue features; $2{,}313$ dimensions in all, with $T{=}5$. \\
Queue encoding & $\phi(Q)=\big(\log(1{+}Q),\ Q/(1{+}Q),\ 1{-}e^{-10Q},\ \min(Q,30)/30\big)$; three features are bounded, and $\log(1{+}Q)$ keeps growing beyond the augmentation support. \\
Normalization & All nine scalar and queue features standardized with training-split means and deviations; embeddings left unnormalized; $B^{\rm raw}>0$, so $\log\bar B$ is defined. \\
Decoding & vLLM sampling at temperature $0.7$ and top-$p$ $0.9$; at most $256$ new tokens for \textsc{Retrieve} and \textsc{Refine} and $512$ for \textsc{Answer}; generation stops at the closing tag. The settings are identical in logging and evaluation; every IQL run uses one fixed sampling seed, and CRAG's five runs vary it. \\
Adapters & One SFT and one DPO LoRA adapter, trained before the term on the previous offering's question--answer material and frozen throughout logging and evaluation. \\
Deployed tutor & The same four action prompts of Appendix~\ref{app:prompts}, with the action chosen by a rule: \textsc{Refine} and \textsc{Answer} without retrieval when a keyword filter marks the query off-topic; otherwise \textsc{Retrieve} first, then \textsc{Retrieve} again while the top-$3$ cosine mean of the latest chunks is below $0.55$ and \textsc{Refine} otherwise, and \textsc{Answer} at the cap or after a \textsc{Refine} that returns no evidence. This rule is the behavior policy of the logs. \\
Search-R1 & A linear three-action head on the backbone's last hidden state, trained with a LoRA adapter that is active only during action selection, so argument generation uses the shared adapters. PPO: learning rate $10^{-5}$, clip $0.2$, KL coefficient $0.02$ to the reference policy, GAE $\lambda{=}0.95$, $\gamma{=}1$, $8$ queries per update, $20{,}000$ updates; each rollout's answer is scored once by GPT-4o. \\
Adaptive-RAG routes & No retrieval: \textsc{Refine}, \textsc{Answer}; single: \textsc{Retrieve}, \textsc{Refine}, \textsc{Answer}; multi-hop: three \textsc{Retrieve} steps, \textsc{Refine}, \textsc{Answer}. On the held-out queries the routes take $5$, $22$ and $73\%$. \\
CRAG gate & Re-retrieve, with the query rewritten by the Iterative Retrieval prompt, when a logistic score over the top-$3$ reranker maximum and the cosine mean and variance falls below $\theta{=}0.5$; its weights are fit once on the $1{,}718$ training queries to predict whether the logged trajectory retrieved again, and fixed across runs. The frozen BGE-reranker-base runs only inside this gate; its latency, under $5\%$ of a \textsc{Retrieve} call, is not charged. \\
Training labels & $R_{\rm qual}$ averages the same three GPT-4o passes used for evaluation, over all $2{,}018$ retained trajectories. \\
Baseline compute & Search-R1's PPO used about $61$ GPU-hours and $160{,}000$ GPT-4o calls per seed; the Adaptive-RAG classifier and the CRAG gate took under one GPU-hour per seed. \\
Timeline & Adapters trained before the term; logging over weeks $1$--$14$ produced the $2{,}608$ queries. Seed $0$ of IQL and of every baseline was trained in week $15$ on the $1{,}718$ training trajectories and served in the study in the final two days, outside the log; seeds $1$--$4$ were trained after the term on the same data and settings. The other post-term runs, the cost-tuned baselines, wide support, return-weighted BC and the HotpotQA replication, used about $1{,}000$ further GPU-hours on the same H200 over the following three months. \\
\bottomrule
\end{tabular*}
\caption{Implementation record. The release uses a $66$-dimensional
stand-in featurizer (Appendix~\ref{app:provenance}).}
\label{tab:app_impl}
\end{table*}

\BfPara{Model and retrieval stack} A frozen Mistral-Small-24B-Instruct
backbone generates the open-vocabulary action argument.
Sequentially trained SFT and DPO LoRA adapters extend the backbone, and
every method shares them, so only the control policy differs across
methods.
The adapters use rank $r{=}16$, scaling factor $32$, and dropout $0.05$.
The adapters act on the attention projections ($q,k,v,o$) and on the gate,
up, and down projections of the MLP.
A frozen BGE-base-en-v1.5 dual encoder ($768$-dim, mean pooling) encodes
queries and chunks.
ChromaDB indexes them with HNSW search~\citep{hnsw2020} in cosine space,
with $M{=}16$, construction $\mathrm{ef}{=}200$, and query
$\mathrm{ef}{=}64$.
The index holds $310$ chunks of about $500$ tokens from the official
lecture slides, assignment specifications, and syllabus, and each
\textsc{Retrieve} returns the top-$3$ chunks.
The value, action-value, and policy heads are two-hidden-layer MLPs of
width $256$ with ReLU.
A Polyak-averaged target $Q$ network uses update rate $0.005$.
The state concatenates the mean-pooled BGE embeddings of the running query,
the reasoning history, and the most recent retrieved chunks.
The state also includes low-dimensional scalar features and a
four-dimensional nonlinear encoding of the Lyapunov queue $Q_i$.
Table~\ref{tab:app_impl} records the full state, the decoding settings, the
deployed tutor's controller, the baseline action rules, and the order in
which data were collected and models trained.

\begin{table}[t]
\centering
\scriptsize
\tabsetup
\renewcommand{\arraystretch}{1.15}
\setlength{\tabcolsep}{6pt}
\newcommand{\propbar}[1]{\textcolor{gray!70}{\rule{#1mm}{2.2mm}}}
\begin{tabular}{@{}l I rr I l@{}}
\toprule
\textbf{Query Type} & \textbf{Count} & \textbf{\%} & \textbf{Distribution} \\
\midrule
Conceptual (course content)     & 1,018 & 39.0 & \propbar{19.5} \\
Assignment clarification        & 560   & 21.5 & \propbar{10.8} \\
Code debugging                  & 532   & 20.4 & \propbar{10.2} \\
Post-hoc explanation            & 208   & 8.0  & \propbar{4.0}  \\
Off-topic / non-academic        & 122   & 4.7  & \propbar{2.4}  \\
Course scheduling               & 88    & 3.4  & \propbar{1.7}  \\
Attendance-related              & 80    & 3.1  & \propbar{1.6}  \\
\midrule
\textbf{Total}                  & \textbf{2,608} & \textbf{100.0} & \\
\bottomrule
\end{tabular}
\caption{Student query types ($N{=}2{,}608$).}
\label{tab:query_types}
\end{table}

\begin{table}[t]
\centering
\scriptsize
\tabsetup
\renewcommand{\arraystretch}{1.25}
\setlength{\tabcolsep}{4pt}
\begin{tabular}{@{}lrrrr@{}}
\toprule
\textbf{Category} & \textbf{Log} & \textbf{Share} & \textbf{$n$} & \textbf{ORACLE std} \\
\midrule
Conceptual (course content) & 1{,}018 & 39.0\% & 117 & \textpm.07 \\
Assignment clarification    & 560 & 21.5\% & 65 & \textpm.09 \\
Code debugging              & 532 & 20.4\% & 61 & \textpm.12 \\
Post-hoc explanation        & 208 & 8.0\%  & 24 & \textpm.14 \\
Off-topic / non-academic    & 122 & 4.7\%  & 14 & \textpm.19 \\
Course scheduling           & 88  & 3.4\%  & 10 & \textpm.22 \\
Attendance-related          & 80  & 3.1\%  & 9  & \textpm.24 \\
\midrule
\textbf{Total} & \textbf{2{,}608} & \textbf{100.0\%} & \textbf{300} & \\
\bottomrule
\end{tabular}
\caption{Stratification of the $N{=}300$ held-out evaluation set over the
seven query categories of Table~\ref{tab:query_types}, allocated by
largest remainder. The last column is ORACLE's per-category Overall
std across runs, as reported in Appendix~\ref{app:stats}.}
\label{tab:app_strata}
\end{table}

\BfPara{Offline training and augmentation} IQL uses expectile
$0.7$, discount $\gamma{=}0.99$, and a fixed $V{=}0.1$.
Its advantage-weighted regression (AWR) step weights each logged action
by $\exp(\beta A)$ with $A=\mathcal{Q}_\theta(\tilde s,a)-\mathcal{V}_\psi(\tilde s)$,
uses inverse temperature $\beta{=}3.0$, and clips the weight at $100$.
All networks train with Adam at learning rate $3\times10^{-4}$ and batch
size $4096$ for $30$ epochs, with five training seeds per configuration.
A seed sets the network initialization and the minibatch order.
The augmented replay, the train/held-out split, and the cost calibration
are shared across seeds, so for the IQL configurations the spread over
seeds isolates optimization randomness; CRAG's runs vary backbone
sampling instead (Appendix~\ref{app:stats}).
The $N{=}300$ queries scored in Section~\ref{sec:eval} are held out.
IQL fits only the remaining $1{,}718$ queries, so the training
queries and the evaluated queries are disjoint.
The split does not establish independence from the SFT and DPO data that adapted
the shared backbone, separation of students or sessions, the absence of
near-duplicate questions, or generalization across time.
Each of the $2{,}018$ trajectories is replayed under $K{=}10$ initial
budget-queue pairs.
The budget follows
$\bar B\sim\mathrm{LogUniform}[\bar B_{\min},\bar B_{\max}]$, and the
initial queue follows $Q_0\sim\mathrm{Unif}[0,10\bar B]$.
The budget range is set relative to the training split's median per-query cost,
$c_{\rm med}\approx 435$ units; the logged mean is $505$ units.
In normalized units $\bar B = B^{\rm raw}/c_{\rm med}$, the four named budgets
of Section~\ref{sec:eval-setup} are $0.60$, $1.03$, $1.61$, and $2.99$
for $B_{\rm tight}$, $B_{\rm low}$, $B_{\rm default}$, and
$B_{\rm loose}$.
These four budgets already span a factor of $5.00$.
An interval of exactly $5\times$ would therefore put the two outermost
budgets on its boundary instead of inside it.
We set the interval slightly wider,
$[\bar B_{\min}, \bar B_{\max}] = [0.576,\ 3.057]$, a factor of $5.31$.
This interval clears $B_{\rm tight}$ by $3.8\%$ and $B_{\rm loose}$ by
$2.3\%$.
During training, the policy thus sees budget-conditioned transitions for
every evaluated budget, with margin on both sides.
The interval was fixed in this way before training, from the four budgets
planned for evaluation.
Under Equation~\ref{eq:aug}, about $8.4\%$ of replays start with $Q_0<1$,
$2.5\%$ with $Q_0<0.3$, and $0.25\%$ with $Q_0<0.03$, the $\lambda<0.3$
bin of Figure~\ref{fig:adaptive_action}.
The augmentation turns the $2{,}018$ logged trajectories into $20{,}180$
budget-conditioned replays before the train/held-out split, and the
$1{,}718$ training trajectories contribute $17{,}180$ of them.
The split is by \emph{query}, not by replay, so no held-out query appears
in training under any budget.
Each replay keeps the logged actions and backbone outputs.
Relabeling changes only the budget and queue inputs and the rewards they
imply, and it adds no counterfactual action outcome.
Coverage of sampled queue values therefore does not establish coverage of
alternative actions or their outcomes at a given query state.
Within a replay $Q_i$ and $\bar B$ stay fixed, and the terminal step
carries a done flag, so IQL does not bootstrap across queries.
At a fixed query state and queue level, neither the reward nor the
transition depends on $\bar B$, which enters training only through the
range $[0,\eta\bar B]$ that its replays draw $Q_0$ from.
This procedure therefore does not teach the cross-query dynamics of the
queue.
The policy learns how a queue level should price a step, and
Equation~\ref{eq:queue} supplies the dynamics at deployment, as in
drift-plus-penalty control, which decides each step by the current queue.

\BfPara{Trajectories and evaluation data} The deployment log holds
$2{,}608$ student queries.
Filtering discards aborted sessions and administrative queries about a
student's own record, such as a grade, which the materials do not
contain; syllabus-answerable scheduling and attendance questions stay.
The filtered log holds $2{,}018$ trajectories, $1{,}718$ for
training and $300$ held out.
The $N{=}300$ held-out queries form a stratified sample over the seven
categories of Table~\ref{tab:query_types}, in proportion to their shares
in the full $2{,}608$-query log rather than in the $2{,}018$ retained
trajectories.
Table~\ref{tab:app_strata} lists the resulting per-category sample sizes.
The per-category standard deviations of Appendix~\ref{app:stats} are
taken across runs within each of these strata.
The released dataset ships this split verbatim, so a reader can recount
the strata instead of recomputing them.
A trajectory has at most five reasoning steps, including the terminal
\textsc{Answer}.
The mean trajectory length in Table~\ref{tab:pareto} is
$\#\text{Retr}+\#\text{Ref}+1$, between $4.29$ and $4.57$ steps at every
budget, so the policy runs close to the cap throughout.
From $B_{\rm loose}$ to $B_{\rm default}$ the mean cost falls by $348$
units.
Retrieval-call overhead accounts for $30.3$ of them,
$30\times(2.95-1.94)$, and generated tokens for the remaining $317.7$
under the cost formula of Section~\ref{sec:method-lyapunov}.
Action counts alone therefore do not explain the saving;
Appendix~\ref{app:stats} separates the generated tokens by action.
At the fifth step, line~\ref{alg:ln-force} of
Algorithm~\ref{alg:oracle-inference} forces the action to
\textsc{Answer}, whose generation is charged like any other step.
The query is not dropped, so every query receives a response and every
trajectory yields exactly one terminal quality score.

\begin{algorithm}[t]
\caption{ORACLE Inference}
\label{alg:oracle-inference}
\small
\begin{algorithmic}[1]
\Require query $x_i$; budget $\bar B$; carried queue $Q_i$; policy $\hat\pi_\phi$
\Ensure final response to $x_i$; queue $Q_{i+1}$
\State $D_0 \leftarrow \varnothing$; $y_{<0} \leftarrow
\varnothing$; $\bar C_i \leftarrow 0$
\For{$t = 0$ to $T-1$} \label{alg:ln-for} \Comment{step cap $T$}
  \State $s_{i,t} \leftarrow (x_i, y_{<t}, D_t)$
  \State $a_{i,t} \sim \hat\pi_\phi(\cdot \mid s_{i,t}, Q_i, \bar B)$ \label{alg:ln-act}
  \If{$t = T-1$} \State $a_{i,t} \leftarrow \textsc{Answer}$ \label{alg:ln-force} \EndIf
  \State execute $a_{i,t}$; $\bar C_i \leftarrow \bar C_i + \bar c_{i,t}$ \label{alg:ln-exec}
  \If{$a_{i,t} = \textsc{Answer}$}
    \State emit final response; \textbf{break}
  \EndIf
  \State update $y_{<t+1}, D_{t+1}$
\EndFor \label{alg:ln-endfor}
\State $Q_{i+1} \leftarrow \max(Q_i + \bar C_i - \bar B,\, 0)$ \label{alg:ln-queue}
\State \Return final response; carry $Q_{i+1}$ to query $i{+}1$ \label{alg:ln-return}
\end{algorithmic}
\end{algorithm}

\BfPara{Retrieval on deployment queries} Two teaching assistants checked
$100$ IQL-held-out deployment queries, sampled in proportion to the
categories of Table~\ref{tab:query_types}, for whether any of the top-$3$
chunks returned by the English-trained encoder contains the fact the
answer needs.
They agreed on $94$ queries and resolved the rest by discussion;
the needed fact was retrieved for $61$, most misses being
conceptual questions worded unlike the slides.

\BfPara{Split overlap} Anonymized student keys show that $118$ of the
$300$ held-out queries come from students with no training query; on
them ORACLE scores $3.70$ at $631$ units and Adaptive-RAG $3.62$ at
$1{,}022$. Eleven held-out queries have a training query at BGE cosine
above $0.95$, and excluding them moves no Overall by more than $0.01$.

\BfPara{Compute and cost calibration} The full stack runs on a single
NVIDIA H200 NVL GPU ($143{,}771$\,MiB).
The host has an AMD EPYC 7453 28-core CPU and $251$\,GB of system memory
and runs Ubuntu 22.04.5 LTS with NVIDIA driver 570.211.01.
vLLM serves Mistral-Small-24B.
Offline IQL operates on precomputed embeddings, and the $135$
classroom IQL runs behind Section~\ref{sec:eval} and
Appendix~\ref{app:protocol}, $27$ configurations with five seeds
each, take about $11$ GPU-hours in total, and the $15$ HotpotQA
runs about $4.3$; Table~\ref{tab:app_impl} lists the baselines'
compute.
With prefix caching at batch size $1$, the measured end-to-end time
per query, including state encoding ($31$\,ms per step) and controller
inference ($9$\,ms per step), is $9.6$\,s for ORACLE at $B_{\rm default}$
and $16.1$\,s for Adaptive-RAG, and per query it correlates with the
proxy cost at $r=0.96$.
Trajectory encoding and GPT-4o judging take most of the wall-clock time.
The software stack is Python 3.11, PyTorch 2.4, Transformers 4.44,
vLLM 0.6.2, and ChromaDB 0.5.5.
We calibrate the unit costs $c_{\rm tok}{=}1$ and $c_{\rm ret}{=}30$ from
wall-clock measurements on this serving stack.
After a $50$-call warmup, we time $500$ \textsc{Retrieve} calls and
$5{,}000$ single-token generations from Mistral-Small-24B-Instruct.
The generations run under steady-state vLLM serving with batch size $1$
and a $4$k-token context.
A \textsc{Retrieve} call covers BGE query encoding, ChromaDB HNSW search at
top-$3$, and prefill of the retrieved chunks into the LLM context.
The median per-token latency is $14.2$\,ms ($\sigma{=}1.1$\,ms), and the
median per-\textsc{Retrieve} latency is $428$\,ms ($\sigma{=}37$\,ms).
The ratio of the two latencies is $30.1\times$, which we round to $30$.
Extrapolating the $392$-unit held-out mean difference to Adaptive-RAG over
the $2{,}608$ logged queries at $14.2$\,ms per unit gives about $4$
H200-hours per term, a proxy-based extrapolation rather than a measured
saving.
The unit therefore charges generated tokens and retrieval calls, including
the prefill of retrieved chunks, but not the prefill of the running
context at later steps.
The ratio shifts under a different GPU, retriever, index size, or
batching regime.
A different serving stack therefore needs the augmented budget range
$[\bar B_{\min}, \bar B_{\max}]$ recalibrated to its own ratio.

\section{Inference Loop}
\label{app:alg}

Algorithm~\ref{alg:oracle-inference} writes out the serving loop that
Section~\ref{sec:method-offline} describes in prose.
With a fixed budget and $Q_0{=}0$, the reflected queue records the largest
cumulative excess over a suffix of the stream, not the signed excess
since the term began.
The operator fixes $B^{\rm raw}$ once before serving.
For each query, lines~\ref{alg:ln-for}--\ref{alg:ln-endfor} run at most
$T{=}5$ steps.
At every step, line~\ref{alg:ln-act} gives the policy
$(s_{i,t}, Q_i, \bar B)$ as input and samples an action.
At the step cap, line~\ref{alg:ln-force} replaces the sample with
\textsc{Answer}.
Line~\ref{alg:ln-exec} executes the action and adds its normalized cost to
$\bar C_i$.
Line~\ref{alg:ln-queue} updates the queue once per query, and
line~\ref{alg:ln-return} carries it to the next query.
Summing the update of line~\ref{alg:ln-queue} over $N$ queries gives
$\sum_{i<N}\bar C_i \le N\bar B + Q_N - Q_0$.
Mean rate stability, $\mathbb{E}[Q_N]/N\to 0$, is therefore sufficient
for the constraint of Equation~\ref{eq:constraint}.
The learned policy is not proved to satisfy that premise.
IQL approximately optimizes a discounted within-query surrogate rather
than solving each query's drift-plus-penalty objective, so neither queue
stability nor the usual Lyapunov performance bounds are established, and
Table~\ref{tab:pareto} measures compliance directly.
The integral term of PID-Lagrangian control~\citep{pidlagrangian2020}
accumulates constraint violation as this queue does, but only in
training.

\section{Released Dataset}
\label{app:provenance}

A reader who runs the released pipeline has to know what each row is.
We therefore separate what the release contains from what the deployment
produced.
Every classroom number in Section~\ref{sec:eval} is measured on the
deployment's queries through its serving stack, and
Section~\ref{sec:eval-hotpot} reports a separate HotpotQA experiment; the retrieval checks on stand-in text
below measure the release artifact instead.
The training trajectories are the real student queries, tutor responses,
and action sequences that the stack executed, and the controllers of
Table~\ref{tab:geval} run on the held-out queries through that same stack.
The policy is fit on those trajectories and on nothing else.
All $2{,}018$ retained trajectories are deployment trajectories, both the
$1{,}718$ used for offline training and the $300$ held out for
evaluation.
Each one carries the \textsc{Retrieve}, \textsc{Refine}, and
\textsc{Answer} steps that the tutor took.
The per-step costs that drive the queue are computed from those logged
steps, not assumed.
The released files are the exportable part of the deployment, and two
parts stay behind.

\BfPara{Language} The course and the tutor both use Korean.
Every student query, tutor response, and course-materials chunk is Korean
text, and the release preserves the logged text except for the stand-ins
described below.
The prompts of Appendix~\ref{app:prompts} and the rubric of
Appendix~\ref{app:rubric} appear in English.
These English strings are the exact inputs issued to the models.
Any Korean text quoted in this paper is translated for presentation.

\BfPara{What the release contains} The release ships the full archive of
$2{,}608$ logged sessions, and the metadata of each session records its
provenance.
The $2{,}018$ sessions that survive filtering form the trajectory subset,
which holds the training and held-out splits.
Of the $2{,}608$ sessions, $2{,}318$ carry the student query and the tutor
response verbatim.
The backbone's own tokenizer measures their \textsc{Answer}-step token
counts.
The remaining $290$ sessions belong to the off-topic, course-scheduling,
and attendance categories, and the release carries stand-in text for them.
These queries are real.
The deployment served them, and Table~\ref{tab:query_types} counts them.
Their text cannot be exported, because the releasable corpus carries
course content only.
The release therefore substitutes constructed queries with the same intent
distribution.
The retrieval index follows the same rule.
The released index lists the $298$ course-corpus chunks by identifier and
embedding only, without their text, and carries the full text of $12$
syllabus chunks written for the release to support the stand-in
administrative queries.

\BfPara{Grounding of the stand-in text} A single syllabus fact table
renders both the stand-in answers and the index chunks that support them.
A stand-in scheduling query is therefore answerable from the index, not
merely paired with a plausible string.
Retrieval measurements confirm this grounding.
Retrieval places a syllabus chunk in the top-$3$ for $94.3\%$ of scheduling
queries and $90.0\%$ of attendance queries, but for only $18.9\%$ of
off-topic queries.
The mechanism predicts this separation, because the policy should answer
off-topic queries without retrieving from the course index.

\BfPara{Step sequences in the release} The deployment executes the full
action sequence for every query, and the numbers in this paper are
computed from these sequences.
The exportable records, however, carry only the query and the response,
not the intermediate steps.
The \textsc{Retrieve} and \textsc{Refine} steps in the released files are
therefore regenerated, not copied.
Two unobserved scalars govern the regeneration, a retrieval propensity and
a \textsc{Retrieve} generation-length scale.
The single anchor $c_{\rm med}{=}435$ on the training split constrains, but
does not uniquely identify, the two scalars; nothing else is tuned.
Two consequences of this fit are not targeted, so they can serve as checks
on the fit.
The regenerated behavior policy makes $2.481$ retrievals per query, inside
the $2.41$ to $3.13$ band of the baselines in
Appendix~\ref{app:protocol}.
The pooled \textsc{Answer} share of this policy is $24.0\%$, against
$22.7\%$ in the logged trajectories (one \textsc{Answer} in
$4.41$ steps; Appendix~\ref{app:protocol}).
Neither quantity enters the calibration.

\BfPara{What the release does and does not reproduce} The release
reproduces the pipeline and the arithmetic.
A reader can run every preprocessing step, the split, the derivation of
$c_{\rm med}$, the state construction, the queue update, and the reward.
Each of these can be checked against this document line by line.
The release does not reproduce the results.
Retraining on it does not return Tables~\ref{tab:geval}
and~\ref{tab:pareto}, the preference shares of
Appendix~\ref{app:ethics}, or Figures~\ref{fig:adaptive_action}
and~\ref{fig:pareto}, and each of three reasons suffices on its own.
First, the step sequences are regenerated.
Second, three categories carry stand-in text.
Third, the release computes the transition rewards from a deterministic
quality proxy instead of the judge of Section~\ref{sec:eval-setup}.
The artifact can therefore be rebuilt end to end without a single API
call.
The judge scores behind the paper's numbers are not redistributed with the
artifact.
The release instead ships the per-response manifest that a judge would
consume.
The manifest supports new judging of the released responses but cannot
recover the original reward labels where text or trajectories were
replaced.
The release illustrates preprocessing, reward relabeling, IQL and queue
updates on surrogate features and trajectories, and is not evidence for
the numbers.
What it does let a reader verify is the pipeline arithmetic, through the
$85$-item check described below.
The $85$ checks validate the release's internal arithmetic, including its
$66$-dimensional state; they do not verify the measured controller, its
original action coverage or the reported tables.
Agreement between the regenerated trajectories and selected aggregate
statistics does not validate the original action support or reward
distribution.
The release is an executable demonstration, not the measured system.
The release's featurizer hashes query tokens into $64$ bins and appends
the queue and the budget, $66$ dimensions in all, so it does not reproduce
the reported $2{,}313$-dimensional controller of Table~\ref{tab:app_impl}.
The measured and released systems differ in state features, intermediate
trajectories, reward labels and available evidence, and agreement of
selected aggregate statistics does not establish reproduction.

\begin{table*}[t]
\centering
\scriptsize
\tabsetup
\renewcommand{\arraystretch}{1.08}
\begin{tabular*}{\textwidth}{@{\extracolsep{\fill}}lll@{}}
\toprule
\textbf{Method} & \textbf{Hyperparameter} & \textbf{Values / Setting} \\
\midrule
             & Training & Online PPO on logged classroom queries \\
             & Reward & Outcome-supervised (GPT-4o Overall on final answer) \\
Search-R1    & Rollout policy & Mistral-Small-24B + LoRA action head \\
             & Optimizer & AdamW \\
             & Update steps & $20{,}000$ on $1{,}718$ training queries \\
\midrule
             & Routing & SFT difficulty classifier over $\{$no-retr., 1-retr., multi-hop$\}$ \\
Adaptive-RAG & Classifier & 3-layer MLP head on BGE query embedding \\
             & Training data & $1{,}718$ queries labeled by logged retrieval count \\
             & Routing threshold & Argmax over softmax probabilities \\
\midrule
             & Confidence gate & Retrieval reranker score against threshold $\theta$ \\
CRAG         & Reranker & BGE-reranker-base, frozen \\
             & Trigger features & Top-$3$ reranker maximum, cosine mean and variance \\
\midrule
             & Training & Offline IQL on augmented trajectories \\
             & Batch size & $4096$ \\
             & Optimizer & Adam, learning rate $3\times10^{-4}$ \\
             & Scheduler & Constant \\
\textsc{ORACLE} & Epochs & $30$ \\
             & Expectile & $0.7$ \\
             & AWR inverse temperature $\beta$ & $3.0$ (weight clipped at $\exp(\beta A)\le 100$) \\
             & Discount $\gamma$ & $0.99$ \\
             & Lyapunov constant $V$ & $0.1$ (fixed) \\
             & $(\bar B, Q_0)$ augmentation & $K{=}10$, $\bar B\sim\mathrm{LogUniform}[\bar B_{\min},\bar B_{\max}]$, $Q_0\sim\mathrm{Unif}[0, 10\bar B]$ \\
\bottomrule
\end{tabular*}
\caption{Settings of the four control policies. Baselines keep the control
family of their originals, re-derived on classroom data and never tuned on
the $N{=}300$ evaluation queries. ORACLE uses reference IQL settings, and
$V{=}0.1$ is fixed a priori (Appendix~\ref{app:protocol} varies it). All
methods share top-$3$ retrieval and the five-step cap.}
\label{tab:app_hyperparameters}
\end{table*}

\BfPara{Determinism and verification} The build is deterministic, so the
same source and seed produce the same bytes.
A verification script accompanies the dataset and checks $85$ items
against the manuscript.
The items include the filtering counts, the derived $c_{\rm med}$, the
release's state dimension, the queue update of Equation~\ref{eq:queue}, and the
reward of Equation~\ref{eq:dpp}, and require the released preprocessing
code to parse every emitted row unmodified.
Provenance records let a reader recompute the split.

\section{Experimental Protocol and Hyperparameters}
\label{app:protocol}

We collect here the setup of the classroom evaluations in
Section~\ref{sec:eval}; Appendix~\ref{app:hotpot} covers HotpotQA.
The classroom experiments share the Mistral-Small-24B-Instruct backbone with
SFT and DPO LoRA adapters, the BGE-base-en-v1.5 retriever, and the
$310$-chunk course-materials index, so differences between methods come
from the control policy alone.
The methods differ in how this policy is trained, parameterized, and
triggered.
Search-R1 uses online PPO, and Adaptive-RAG routes with an SFT
classifier.
CRAG uses threshold-gated re-retrieval, and ORACLE uses offline IQL on
augmented trajectories, each over five seeds.

\begin{table*}[t]
\centering
\small
\tabsetup
\renewcommand{\arraystretch}{1.2}
\setlength{\tabcolsep}{4pt}
\begin{tabular}{@{}P{0.155\linewidth}P{0.235\linewidth}P{0.27\linewidth}P{0.27\linewidth}@{}}
\toprule
\textbf{Experiment} & \textbf{Compared Methods} & \textbf{Controlled Factors} & \textbf{Evaluation Output} \\
\midrule
G-Eval main quality
& Search-R1, Adaptive-RAG, CRAG, \textsc{ORACLE}; deployed tutor (logged)
& Same $N{=}300$ held-out queries (stratified by category), shared backbone, retriever, and index, $B_{\rm default}$ for ORACLE
& Helpfulness, Comprehensiveness, Conciseness, Overall (0--5, five-run mean$\pm$std), Win\%, Cost \\
Human preference
& Search-R1, Adaptive-RAG, CRAG, \textsc{ORACLE}
& Same in-interface protocol, hidden identity, randomized left/right, two attention checks per session
& Win / Tie / Lose marginal rates ($30$ students, $684$ retained judgments) \\
Quality--cost operating points
& One ORACLE checkpoint per seed at seven budgets from $260$ to $1300$; queue-only and no-queue policies at $260$, $450$, $700$ and $1300$
& Same checkpoint, same $N{=}300$ queries in a fixed order from $Q_0{=}0$, same backbone and retriever
& Overall (five-run mean$\pm$std), per-query Cost, violation of the mean cost $\max(\text{Cost}-B,0)$, average \#Retrieve, \#Refine \\
Adaptive behavior
& One seed's ORACLE checkpoint at the four named budgets of Table~\ref{tab:pareto}
& Same checkpoint, $2{,}018$ retained trajectories replayed in log order, $Q_0{=}0$
& Per-step action shares across five $\lambda_i$ bins \\
\bottomrule
\end{tabular}
\caption{Selected classroom evaluation protocols of
Section~\ref{sec:eval}. Every experiment holds the backbone, the adapters,
the retriever, and the index fixed, so only the control policy differs
across methods.}
\label{tab:app_protocol_summary}
\end{table*}

\BfPara{What ``reproduced'' means for the baselines} No baseline runs in
its published configuration, because none has a published configuration
for this setting.
A comparison against a public-QA configuration would also confound the
controller with the domain.
We therefore transplant three components instead of reusing them.
First, the shared classroom-adapted Mistral-Small-24B-Instruct with the
same SFT and DPO adapters replaces each original \emph{backbone}, so no
method has a generation advantage.
Second, every method uses the three-action set of
Section~\ref{sec:method-mdp} as its \emph{action space}.
Search-R1's controller thus selects among the same actions as ORACLE, not
between retrieving and stopping.
Third, the \emph{reward or trigger signal} is re-derived on classroom
data.
Search-R1's outcome supervision uses the GPT-4o Overall score of the final
answer.
Adaptive-RAG's difficulty classifier is trained on the $1{,}718$ training
queries, each labeled by the number of retrievals in its logged
trajectory (zero, one, or more).
CRAG's confidence gate is thresholded on the retriever of this paper.
Each baseline keeps the family of its control mechanism, namely online
PPO on outcome reward, difficulty routing, and confidence-gated
re-retrieval, but its action space and supervision change.
The original Adaptive-RAG classifier learns which pipeline answers
correctly, and ours learns the logged retrieval count.
The original CRAG corrects with web search and document refinement, and
ours re-retrieves from the course index.
The comparison therefore concerns these adaptations, not the published
systems or cost-tuned versions of their controllers.
Table~\ref{tab:app_hyperparameters} lists the four control policies'
settings, and Table~\ref{tab:app_protocol_summary} the compared methods,
fixed factors and metrics of each experiment.
The untuned adaptations of Table~\ref{tab:geval} receive no $\bar B$ or
cost signal, because none defines one.
Holding the English-trained retriever fixed controls the implementation
but does not exclude differential effects on controllers that retrieve
at different rates.
At $B_{\rm default}$, Adaptive-RAG issues $2.41$ retrievals per query, CRAG
$2.78$ and Search-R1 $3.13$.

\BfPara{Cost-weight bins of Figure~\ref{fig:adaptive_action}} The figure
uses one seed's checkpoint and replays the $2{,}018$ retained
trajectories in log order at each of the four budgets from $Q_0{=}0$,
assigning each step to a bin by the effective cost weight
$\lambda_i = Q_i/V$ of its query, with edges $0.3$, $1$, $3$ and $30$.
Pooled over the budgets, the five bins hold $12{,}051$,
$2{,}748$, $4{,}014$, $6{,}306$ and $9{,}983$ steps.
$B_{\rm loose}$ falls almost entirely in the first bin ($8{,}701$ of
$8{,}861$ steps) and $B_{\rm tight}$ in the last ($8{,}681$ of
$8{,}724$), because the $B_{\rm tight}$ queue reaches $Q_i\ge 0.3$ after
its first query and leaves the support for that budget,
$\eta\bar B\approx 6$, after about twenty queries.
On the $300$ held-out queries, Equation~\ref{eq:queue} puts the final
$B_{\rm tight}$ queue at no less than $300(398-260)/435\approx 95$,
against an augmentation maximum of $\eta\bar B=10\cdot 260/435\approx 6.0$.
$B_{\rm default}$ spreads over the first four bins ($2{,}652$, or $30\%$,
$1{,}768$, $2{,}231$, $2{,}189$ steps) and $B_{\rm low}$ over
all five ($694$, $868$, $1{,}735$, $4{,}078$,
$1{,}302$), so the middle bins come from budgets near the logged
spend.
The per-bin shares for \textsc{Retrieve} are $57$, $50$, $45$,
$39$ and $32\%$, and within $B_{\rm low}$ alone $56$, $50$,
$45$, $40$ and $33\%$.
The bound uses the five-seed mean; the lowest-cost seed, at $389$ units,
still gives $300(389-260)/435\approx 89$.
The tight-budget failure therefore combines limited logged action
coverage with extrapolation beyond the sampled queue range, and these
experiments do not isolate the two.
The replay includes the $1{,}718$ training queries, on which the policy
stays closer to the logged action sequences it was fit on, so its
per-step shares differ from the held-out counts of
Table~\ref{tab:pareto}.

\BfPara{Queue evolution across the stream} Figure~\ref{fig:adaptive_queue}
shows the overrun-rate trace $Q_i/i$ for the four original budgets,
with costs and budgets normalized by $c_{\rm med}{=}435$ as in
Equation~\ref{eq:queue}. This $1{,}000$-query trace is separate from the
$300$-query evaluation streams of Table~\ref{tab:pareto}.
The tight-budget curve remains positive near $0.32$, the low-budget
curve shows a smaller residual overrun, and the default and loose
curves stay near zero. These are finite-stream traces.

\begin{figure}[t]
\centering
\includegraphics[scale=0.61,trim=0 -4pt 0 0]{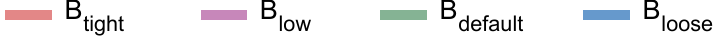}\\
\includegraphics[width=1.00\linewidth]{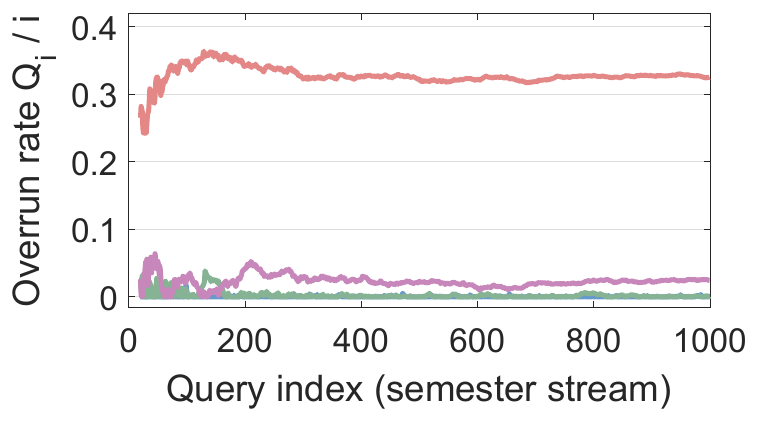}
\caption{Queue overrun rate $Q_i/i$ over $1{,}000$ queries at raw budgets
$260$, $450$, $700$ and $1{,}300$ ($B_{\rm tight}$, $B_{\rm low}$,
$B_{\rm default}$ and $B_{\rm loose}$). The tight-budget curve remains
near $0.32$; the default and loose curves stay near zero.}
\label{fig:adaptive_queue}
\end{figure}

\BfPara{Budget changes and query order} One checkpoint per seed runs the
$300$ held-out queries in log order with $B_{\rm default}$ for queries
$1$--$100$, $B_{\rm low}$ for $101$--$200$ and $B_{\rm loose}$ for
$201$--$300$, carrying the queue across the switches.
Segment mean costs are $622$, $467$ and $958$ units.
After the switch to $B_{\rm loose}$ the queue empties within $6$
queries.
Per seed, the mean costs are $389$--$407$ at $B_{\rm tight}$,
$447$--$464$ at $B_{\rm low}$ (two seeds below $450$),
$611$--$641$ at $B_{\rm default}$ and $958$--$991$ at
$B_{\rm loose}$, so every seed meets the two higher budgets.
Five random orderings of the held-out stream at each fixed budget move
the mean cost by at most $9$ units, and the $B_{\rm low}$ overrun
ranges from $0$ to $15$ units across them.

\begin{table*}[t]
\centering
\scriptsize
\tabsetup
\renewcommand{\arraystretch}{1.07}
\setlength{\tabcolsep}{4pt}
\begin{tabular*}{0.48\textwidth}[t]{@{\extracolsep{\fill}}llcc@{}}
\toprule
\textbf{Variant} & \textbf{Setting} & \textbf{Overall} & \textbf{Cost} \\
\midrule
Queue only & $B_{\rm tight}$ & 3.44\textpm.08 & 401\sd{12} \\
 & $B_{\rm low}$ & 3.59\textpm.06 & 461\sd{12} \\
 & $B_{\rm default}$ & 3.70\textpm.06 & 633\sd{15} \\
 & $B_{\rm loose}$ & 3.77\textpm.07 & 981\sd{18} \\
\midrule
No queue & $B_{\rm tight}$ & 3.58\textpm.07 & 669\sd{16} \\
 & $B_{\rm low}$ & 3.59\textpm.06 & 676\sd{16} \\
 & $B_{\rm default}$ & 3.60\textpm.06 & 688\sd{16} \\
 & $B_{\rm loose}$ & 3.61\textpm.06 & 702\sd{17} \\
\midrule
Fixed $\lambda$ & $\lambda{=}1.0$ & 3.38\textpm.07 & 455\sd{13} \\
 & $\lambda{=}0.3$ & 3.66\textpm.06 & 648\sd{15} \\
 & $\lambda{=}0.1$ & 3.72\textpm.06 & 1075\sd{19} \\
\midrule
$\lambda$-conditioned & $\lambda{=}1.0$ & 3.52\textpm.07 & 462\sd{12} \\
 & $\lambda{=}0.3$ & 3.68\textpm.06 & 641\sd{14} \\
 & $\lambda{=}0.1$ & 3.75\textpm.06 & 1012\sd{18} \\
\midrule
Retrieval cap & $k{=}1$ & 3.49\textpm.05 & 573\sd{13} \\
 & $k{=}2$ & 3.60\textpm.05 & 842\sd{16} \\
\midrule
$\lambda$-cond.\ + feedback & $B_{\rm tight}$ & 3.42\textpm.08 & 441\sd{12} \\
 & $B_{\rm low}$ & 3.53\textpm.07 & 471\sd{13} \\
 & $B_{\rm default}$ & 3.68\textpm.06 & 652\sd{15} \\
 & $B_{\rm loose}$ & 3.76\textpm.06 & 1143\sd{20} \\
\midrule
Matched + feedback & $B_{\rm tight}$ & 3.44\textpm.08 & 404\sd{12} \\
 & $B_{\rm low}$ & 3.59\textpm.06 & 459\sd{12} \\
 & $B_{\rm default}$ & 3.70\textpm.06 & 630\sd{15} \\
 & $B_{\rm loose}$ & 3.77\textpm.07 & 978\sd{18} \\
\midrule
Cost-matched route & -- & 3.53\textpm.06 & 641\sd{14} \\
\bottomrule
\end{tabular*}\hfill
\begin{tabular*}{0.48\textwidth}[t]{@{\extracolsep{\fill}}llcc@{}}
\toprule
\textbf{Variant} & \textbf{Setting} & \textbf{Overall} & \textbf{Cost} \\
\midrule
Token cap & $m{=}112$ & 3.41\textpm.07 & 538\sd{13} \\
 & $m{=}160$ & 3.52\textpm.06 & 721\sd{15} \\
\midrule
Wide support & $B_{\rm tight}$ & 3.43\textpm.08 & 387\sd{11} \\
 & $B_{\rm low}$ & 3.59\textpm.06 & 452\sd{12} \\
 & $B_{\rm default}$ & 3.70\textpm.06 & 629\sd{15} \\
 & $B_{\rm loose}$ & 3.77\textpm.07 & 979\sd{18} \\
\midrule
Return-weighted BC & $B_{\rm tight}$ & 3.41\textpm.08 & 405\sd{12} \\
 & $B_{\rm low}$ & 3.56\textpm.07 & 467\sd{12} \\
 & $B_{\rm default}$ & 3.67\textpm.06 & 639\sd{15} \\
 & $B_{\rm loose}$ & 3.75\textpm.07 & 992\sd{18} \\
\midrule
Search-R1 + cost & $\lambda{=}1.0$ & 3.46\textpm.08 & 571\sd{14} \\
 & $\lambda{=}0.3$ & 3.57\textpm.07 & 774\sd{16} \\
\midrule
Two-sided queue & $B_{\rm tight}$ & 3.45\textpm.08 & 399\sd{11} \\
 & $B_{\rm low}$ & 3.60\textpm.06 & 456\sd{12} \\
 & $B_{\rm default}$ & 3.74\textpm.06 & 689\sd{15} \\
 & $B_{\rm loose}$ & 3.80\textpm.07 & 1187\sd{19} \\
\midrule
Search-R1 + cost, tuned & $B_{\rm tight}$ & 3.27\textpm.09 & 412\sd{12} \\
 & $B_{\rm low}$ & 3.38\textpm.08 & 452\sd{12} \\
 & $600$ & 3.50\textpm.07 & 597\sd{14} \\
 & $B_{\rm default}$ & 3.53\textpm.07 & 694\sd{15} \\
 & $B_{\rm loose}$ & 3.55\textpm.07 & 1276\sd{21} \\
\midrule
Static, per budget & $B_{\rm tight}$ & 3.43\textpm.08 & 392\sd{11} \\
 & $B_{\rm low}$ & 3.59\textpm.06 & 447\sd{12} \\
 & $B_{\rm default}$ & 3.70\textpm.06 & 671\sd{15} \\
 & $B_{\rm loose}$ & 3.78\textpm.07 & 985\sd{18} \\
\bottomrule
\end{tabular*}
\caption{All entries of Table~\ref{tab:ablation} except ORACLE
(Table~\ref{tab:pareto}) on the $N{=}300$ held-out queries. Overall:
mean$\pm$std over five runs (three for Search-R1 + cost); cost:
per-query bootstrap standard error within runs, averaged over runs.}
\label{tab:app_alternatives}
\end{table*}

\BfPara{Added controls} Table~\ref{tab:app_alternatives} lists every
entry of Table~\ref{tab:ablation} with its standard deviation.
The queue-only policy is ORACLE with $\bar B$ removed from the state,
trained on the same replays.
The $\lambda$-conditioned policy uses the IQL settings of
Table~\ref{tab:app_hyperparameters} on the same logs.
Each replay draws $\lambda\sim\mathrm{LogUniform}[0.03, 3]$ in
place of $(\bar B, Q_0)$, the reward is $R_{\rm qual}-\lambda\bar c_{i,t}$,
and $\lambda$ replaces $(Q_i, \bar B)$ as the policy input.
One checkpoint per seed is evaluated at $\lambda\in\{1.0, 0.3, 0.1\}$.
At equal $\lambda=Q_i/V$, ORACLE's reward is $V$ times this policy's
reward, and ORACLE's augmentation reaches effective weights up to
$\eta\bar B_{\max}/V\approx 306$ against $3$ here, so the same AWR
inverse temperature does not match the advantage weights.
Writing $\lambda_i=Q_i/V$, the queue update becomes
$\lambda_{i+1}=\max\{\lambda_i+(\bar C_i-\bar B)/V,0\}$.
The feedback control applies this update to the $\lambda$-conditioned
policy at deployment, starting from $\lambda_0{=}0$ and flooring the policy
input at $0.03$, the lowest trained weight, at the four budgets in the
same query order.
The matched variant trains the same $\lambda$-conditioned policy with
reward $V R_{\rm qual}-\lambda V\bar c_{i,t}$, which equals ORACLE's reward at
$\lambda=Q_i/V$, and draws $\lambda=Q_0/V$ from the replay distribution of
Equation~\ref{eq:aug}, so its scale and weight range match ORACLE's; it
runs with the same feedback update and AWR settings, and its policy
reads $\lambda$ through the queue encoding of Table~\ref{tab:app_impl}
applied to $V\lambda$.
The retrieval cap runs Adaptive-RAG unchanged until its $k$-th retrieval
and then forces \textsc{Answer}, for $k\in\{1, 2\}$.
The token cap limits every generation step of Adaptive-RAG to $m$ new
tokens, \textsc{Answer} included, for $m\in\{112, 160\}$, two values whose
costs, $538$ and $721$ units, bracket ORACLE's $626$ at
$B_{\rm default}$.
Fixed-$\lambda$ policies use the reward $R_{\rm qual}-\lambda\bar c_{i,t}$
with $\lambda$ held constant and no queue or budget input, under the same
AWR inverse temperature.
The queue-only and no-queue policies are evaluated at the four named
budgets of Table~\ref{tab:pareto} in the same query order.
The deployed-tutor row of Table~\ref{tab:geval} scores the logged
responses to the $300$ held-out queries with the same rubric and three
passes; its cost comes from the logged steps, and it is a single run.
The logged trajectories average $4.41$ steps, and $9\%$ of them
answer before step four.
The wide-support variant retrains ORACLE with
$Q_0\sim\mathrm{Unif}[0,100]$ for every $\bar B$ in place of
$[0,\eta\bar B]$, which covers the $B_{\rm tight}$ queue throughout the
stream.
Return-weighted behavior cloning (BC) keeps ORACLE's state, replays and
AWR extraction but weights each logged action by $\exp(\beta\hat G)$,
clipped at $100$ as in AWR, where $\hat G$ is the Monte Carlo return of
Equation~\ref{eq:dpp}'s reward from that step, standardized within each
minibatch, instead of IQL's advantage.
The cost-penalized Search-R1 adds $-\lambda\bar c_{i,t}$ to its PPO reward
for $\lambda\in\{0.3,1.0\}$, three seeds each, with all other settings of
Table~\ref{tab:app_impl}.
The cost-matched route raises Adaptive-RAG's classifier threshold for
the multi-hop route until its mean cost on the training queries matches
ORACLE's training-query cost at $B_{\rm default}$, $618$ units, which lowers
the multi-hop share from $73\%$ to $8\%$; no held-out query enters the
choice.
The per-budget static controller trains IQL with ORACLE's reward
$VR_{\rm qual}-\lambda V\bar c_{i,t}$ at a fixed $\lambda$, retrained for each
budget; $\lambda$ is set by bisection so that the mean cost on a
$200$-query calibration subset of the training trajectories equals the
budget, five seeds per budget.
The deadline-mix stream draws $600$ queries with replacement from the
$300$ held-out queries, weighting categories by their shares in the four
deadline weeks (debugging $34\%$, assignment $31\%$, conceptual $24\%$,
post-hoc $6\%$, other $5\%$), and is reshuffled per seed.
The intermediate budgets $500$, $550$ and $600$ ($\bar B=1.15$, $1.26$ and
$1.38$) lie inside the augmentation range and use the same checkpoints.
The full-stream runs replay all $2{,}018$ queries in log order at $450$
and $600$ with one checkpoint per seed.
The early-answer intervention takes the training trajectories that
answer at step four or five, generates a forced \textsc{Answer} after
their first or second step, so that it lands at step two or three, with
the same backbone and decoding settings, scores each with the three
GPT-4o passes, and adds $236$ or $547$ of these truncated trajectories,
drawn uniformly, so that $20\%$ or $31\%$ of the training trajectories
answer before step four; ORACLE is then retrained with every other
setting unchanged.
The size control instead adds $547$ full-length training trajectories
resampled with replacement.
ORACLE, the matched checkpoint and the static controllers train on the
same $1{,}718$ trajectories.
The static map evaluates the matched $\lambda$-conditioned checkpoint,
the same weights that run with feedback, with a constant $\lambda$ per
budget, chosen by bisection on $\lambda\in[0.03,306]$ to a tolerance of
$2$ units until the mean cost on a $200$-query calibration subset, also
used for policy training, equals the budget; a target below the
reachable minimum takes the largest $\lambda$, and calibration queries
are therefore not independent of policy fitting.
The margin variant calibrates the same way to a fraction of each
budget, chosen in steps of $1\%$ as the largest fraction that keeps the
static map under both $600$ and $700$ on the deadline-mix stream ($91\%$);
it is then applied unchanged to the other streams.
The exam-week stream draws $600$ held-out queries with replacement at the
category mix of the two examination weeks (conceptual $58\%$, post-hoc
$17\%$, debugging $12\%$, assignment $8\%$, other $5\%$).
The later-term split orders the logs by week: the $1{,}311$
trajectories of weeks $1$--$10$ train every controller, $200$ of them
also calibrate the static controllers, and the evaluation stream holds
the $241$ queries of weeks $11$--$14$ from anonymized student keys
absent before week $11$, in log order; the five runs share this stream.
The two-sided queue replaces the reflection at zero with a floor at
$-\eta\bar B/2$ and draws $Q_0\sim\mathrm{Unif}[-\eta\bar B/2,\eta\bar B]$ in
the augmentation; its queue features use the signed forms
$\mathrm{sign}(Q)\log(1{+}|Q|)$, $Q/(1{+}|Q|)$, $\mathrm{sign}(Q)(1{-}e^{-10|Q|})$
and $\mathrm{clip}(Q,-30,30)/30$, and every other setting is unchanged.
The reflected form stays the default because it needs neither negative
replays nor this encoding.
The tuned Search-R1 + cost bisects its penalty weight per budget with the
same calibration rule, three seeds each.
On HotpotQA the bridge-only stream draws $1{,}000$ questions with
replacement from the $\approx 800$ bridge questions of the development
sample.
The BGE-M3 replication re-runs the logging rule on the $2{,}018$ logged
queries with BGE-M3 dense retrieval over the same $310$ chunks,
re-scores the regenerated trajectories with the three GPT-4o passes,
re-measures $c_{\rm ret}/c_{\rm tok}{=}34$ ($483$\,ms per \textsc{Retrieve})
and $c_{\rm med}{=}441$, and retrains ORACLE and Adaptive-RAG on the same
split; the $100$ checked queries hold the needed fact for $79$.
Table~\ref{tab:app_shift} gives their operating points.

\begin{table}[t]
\centering
\scriptsize
\tabsetup
\renewcommand{\arraystretch}{1.1}
\setlength{\tabcolsep}{1.6pt}
\begin{tabular}{@{}ll I cccc@{}}
\toprule
\textbf{Stream} & \textbf{Control} & $450$ & $500$ & $600$ & $700$ \\
\midrule
Held-out & ORACLE & 3.60/456 & 3.63/494 & 3.68/588 & 3.71/626 \\
 & Static map & 3.59/448 & 3.62/497 & 3.68/593 & 3.70/668 \\
 & Per budget & 3.59/447 & -- & 3.68/592 & 3.70/671 \\
\midrule
Deadline mix & ORACLE & 3.56/471 & 3.60/506 & 3.66/597 & 3.69/694 \\
 & Static map & 3.57/495 & 3.61/549 & 3.66/650 & 3.69/757 \\
 & Per budget & 3.57/496 & -- & 3.66/652 & 3.69/758 \\
\midrule
Later term & ORACLE & 3.54/471 & 3.57/508 & 3.63/596 & 3.67/690 \\
 & Static map & 3.55/499 & 3.58/553 & 3.64/656 & 3.68/765 \\
 & Per budget & 3.55/497 & -- & 3.64/654 & 3.68/762 \\
\midrule
Full stream & ORACLE & 3.61/459 & -- & 3.69/591 & -- \\
\midrule
Held-out & Matched + fb & 3.59/459 & 3.62/496 & 3.68/591 & 3.70/630 \\
Deadline mix & Matched + fb & 3.56/474 & 3.60/508 & 3.66/598 & 3.69/693 \\
Later term & Matched + fb & 3.54/473 & 3.57/510 & 3.63/597 & 3.67/691 \\
Held-out & Static, $91\%$ & -- & -- & 3.66/540 & 3.68/608 \\
Deadline mix & Static, $91\%$ & -- & -- & 3.64/593 & 3.68/690 \\
Later term & Static, $91\%$ & -- & -- & 3.62/597 & 3.67/694 \\
Exam weeks & ORACLE & -- & -- & 3.67/599 & 3.70/697 \\
 & Matched + fb & -- & -- & 3.67/599 & 3.70/696 \\
 & Static map & -- & -- & 3.70/684 & 3.73/798 \\
 & Static, $91\%$ & -- & -- & 3.68/622 & 3.71/726 \\
BGE-M3 & ORACLE & -- & 3.71/493 & 3.75/590 & 3.79/648 \\
\midrule
 & & $260$ & $450$ & $700$ & \\
Early $20\%$ & ORACLE & 3.43/351 & 3.59/447 & 3.71/621 & \\
Early $31\%$ & ORACLE & 3.40/314 & 3.57/438 & 3.70/617 & \\
Size control & ORACLE & 3.45/397 & 3.60/455 & 3.71/625 & \\
\bottomrule
\end{tabular}
\caption{Overall\,/\,mean cost for the added classroom settings, means
over five runs. Static map: the matched checkpoint with a calibrated
constant multiplier; per budget: a fixed weight retrained per budget.
BGE-M3 Adaptive-RAG: 3.75/1061. HotpotQA bridge-only stream (F1/cost):
ORACLE .566/581 at $577$ and .571/897 at $902$; static map
.563/618 and .570/961. The last three rows retrain ORACLE
on logs with added early answers or, as a size control, $547$
full-length ones.}
\label{tab:app_shift}
\end{table}

\BfPara{Sensitivity to $V$ and $\eta$} Retraining with one constant
changed and evaluating at $B_{\rm default}$ gives $3.66$ Overall at
$571$ units for $V{=}0.03$, $3.74$ at $688$ for $V{=}0.3$,
$3.70$ at $631$ for $\eta{=}5$, and $3.70$ at $622$ for
$\eta{=}20$, against $3.71$ at $626$ for the reference values.
A larger $V$ buys quality with cost, as
drift-plus-penalty control predicts, and $\eta$ barely matters in this
range, so the $B_{\rm default}$ point is insensitive to how much training
mass sits near an empty queue. The near-zero queue regime, where $98\%$
of $B_{\rm loose}$ steps and $30\%$ of $B_{\rm default}$ steps run,
receives little augmentation mass ($0.25\%$ of
replays start below $Q_0{=}0.03$, the $\lambda<0.3$ bin, and $2.5\%$ below
$0.3$), and halving or doubling $\eta$ moves
the $B_{\rm default}$ point by at most $5$ units and $0.01$ Overall.

\section{Human Study and Ethics Procedures}
\label{app:ethics}

This appendix documents the preference study of
Section~\ref{sec:eval-setup} and the course-fact check.

\BfPara{Approval, consent, and privacy} The deployment and the research
use of its anonymized logs are approved at the departmental and
institutional levels (approving unit withheld for review).
At the start of the term, students are told that their anonymized
interactions can be used for research.
They also receive an opt-out with no effect on grades or standing.
The $30$-student preference study is voluntary, separately consented
(Figure~\ref{fig:study-instructions}), uncompensated, and withdrawable at
any time without consequence.
Before analysis or release, de-identification removes student
identifiers, names, and contact fields and checks free text for personal
information.
Appendix~\ref{app:licenses} gives the release terms for the code and the
de-identified trajectory dataset.

\begin{figure}[b]
  \centering
  \scriptsize
  \begin{tcolorbox}[title=Participant Instruction Screen, left=5pt, right=5pt]
  This study is a student preference survey evaluating the
  response quality of a course-assistant AI. For each query, two
  anonymized systems produce a response, and you select whichever
  response was more helpful. If neither is more helpful than the
  other, select ``no preference'' rather than guessing.
  Participation is voluntary,
  uncompensated, withdrawable at any time, and has no effect on
  your grade. Only the query text, the two displayed responses,
  and your chosen preference are logged; no personal identifiers
  are recorded. Two attention-check pairs are inserted at random
  in each session, and sessions that miss both checks are
  excluded from analysis. Press ``I agree'' below to continue.
  \end{tcolorbox}
  \caption{Consent and instruction screen shown to the $30$
  preference-study participants before the first paired comparison,
  lightly normalized for typesetting.}
  \label{fig:study-instructions}
\end{figure}

\BfPara{Participants and instructions} Before the first paired
comparison, each of the $30$ participants sees a consent and
instruction screen.
They are undergraduates in the one-semester introductory programming
course that produced the deployment logs.
Any enrolled student can participate, so the annotator population is the
enrolled cohort of that course.
Participants contributed a median of $23$ judgments each (range
$14$--$36$), possibly over several sessions linked by an
anonymous key used only to cluster the bootstrap; every participant keeps
at least one retained session.
The study collects no demographic attributes beyond course enrollment,
such as age, gender, or prior programming experience.
This choice keeps participation low-friction and preserves anonymity
within a small cohort.
The consent screen of Figure~\ref{fig:study-instructions} discloses four
facts.
Two anonymized systems alternate, and the participant picks the more
helpful response or records no preference.
Participation is voluntary, uncompensated, and withdrawable at any time
without effect on grades.
The system logs only the chosen preference, the query, and the two
displayed responses.
Each session contains two attention-check pairs, and sessions that fail
both checks are discarded.
No risk beyond ordinary classroom interaction is anticipated, and none is
reported.

\begin{table}[t]
\centering
\scriptsize
\tabsetup
\renewcommand{\arraystretch}{1.25}
\setlength{\tabcolsep}{12pt}
\begin{tabularx}{\columnwidth}{@{}X I ccc@{}}
\toprule
\textbf{Method} & \textbf{Win\%} & \textbf{Tie\%} & \textbf{Lose\%} \\
\midrule
Search-R1    & 36 & 20 & 44 \\
CRAG         & 39 & 20 & 41 \\
Adaptive-RAG & \underline{41} & 20 & \underline{39} \\
\midrule
\textbf{ORACLE} & \textbf{44} & 20 & \textbf{36} \\
\bottomrule
\end{tabularx}
\caption{Pairwise human preference: Win/Tie/Lose share
per method from the 30-student study ($684$ judgments). Each row is
its own appearances, rounded to the nearest percent.
\textbf{Bold}/\underline{underline}: best/second.}
\label{tab:human}
\end{table}

\BfPara{Interface protocol and aggregation} ORACLE runs at
$B_{\rm default}$, and its queue starts from zero at the start of the
study.
For each live query, the
interface samples two of the four systems uniformly from the six possible
pairs.
The interface hides model identity and randomizes the left and right
order.
The participant chooses the more helpful response or, as a third option,
records no preference.
The no-preference rate is the Tie column of Table~\ref{tab:human}.
A no-preference judgment adds one tie to each of the two systems it
compares, so ties enter both systems' rows; equal per-system tie rates
are not guaranteed.
Discarding the sessions that fail both attention-check pairs, a
session-level rule, removes $28$ of the $712$ collected judgments and
leaves $684$; the $712$
exclude the attention-check pairs themselves.
Each retained judgment adds one appearance to each of the two systems it
compares.
The $684$ judgments thus produce $1{,}368$ system appearances, an average
of $342$ per system under uniform sampling over the six pairs.
The realized counts are $339$ for ORACLE, $338$ for
Adaptive-RAG, $358$ for CRAG and $333$ for Search-R1, and each
of the six pairs received $105$--$121$ judgments.
Table~\ref{tab:human} reports per-appearance marginal rates.
For a given system, the Win, Tie, and Lose entries are the shares of its
own appearances that it wins, ties, and loses.
Each row therefore sums to $100\%$, and the four rows do not sum to
$100\%$ together.
Across systems, every win is another system's loss, so the
appearance-weighted totals of the Win and Lose columns agree.
The per-system appearance counts are not exactly equal, because pair
assignment is sampled, not balanced by construction.
Table~\ref{tab:human} rounds the shares $k/n_m$ over these counts to the
nearest whole percent.

\BfPara{Course-fact check} Two teaching assistants of the course, who
did not see system identities, checked the responses of ORACLE and
Adaptive-RAG (seed $0$, $B_{\rm default}$) to the $84$ held-out
scheduling, attendance, and assignment-clarification queries against
the syllabus and assignment specifications.
Each marked whether a response explicitly contradicted the materials;
abstentions counted as non-contradictions.
A response that abstains or omits a required fact can therefore be
labeled a non-contradiction; the audit measures explicit contradiction,
not answer correctness or completeness.
They agreed on $163$ of $168$ responses ($97.0\%$; Cohen's
$\kappa=0.80$, with $14$ and $13$ responses marked wrong) and
resolved the other five by discussion.
On these $84$ queries ORACLE contradicted the materials $7$ times and
Adaptive-RAG $6$ times; a Wald interval on the paired difference
($4$ ORACLE-only errors, $3$ Adaptive-RAG-only) is $[-5.0, 7.4]$ points,
and the exact McNemar test gives $p=1.00$; no student identifier was
shown.

\BfPara{Grounded completeness audit} Before seeing any response, the
same two teaching assistants listed for each of the $300$ held-out
queries the facts from the slides, syllabus or assignment specifications
that a complete answer needs (median $2$, range $1$--$5$); $23$ queries
with no course-grounded fact, the off-topic ones and some debugging
queries, count as complete when the response addresses the request
without a false course claim.
They then labeled the seed-$0$ responses of ORACLE at $B_{\rm default}$,
$B_{\rm low}$ and $B_{\rm tight}$, Adaptive-RAG, the cost-matched route,
Search-R1 + cost at $\lambda{=}0.3$ and the deployed tutor, shown in random
order without system identity, as complete (every required fact, no
contradiction), incomplete (a required fact missing, no contradiction),
contradicting, or abstaining.
They agreed on $1{,}853$ of $2{,}100$ labels ($\kappa=0.78$) and resolved
the rest by discussion.
The counts, complete/incomplete/contradicting/abstaining, are
$171/96/21/12$ for ORACLE at $B_{\rm default}$, $155/109/23/13$ at
$B_{\rm low}$, $143/119/23/15$ at $B_{\rm tight}$, $175/95/20/10$ for
Adaptive-RAG, $156/105/24/15$ for the cost-matched route,
$160/101/25/14$ for Search-R1 + cost and $152/109/27/12$ for the deployed
tutor.
Section~\ref{sec:eval-quality} reports paired bootstrap intervals over
queries; the $84$-query check above is contained in this audit with the
same contradiction labels.
On the $241$ later-term queries at budget $600$, the same procedure
labels $134$ of ORACLE's answers complete against $128$ for the static
map calibrated to $91\%$ ($55.6\%$ against $53.1\%$).
On the $108$ assignment, post-hoc, scheduling and attendance queries,
$55$ of ORACLE's answers at $B_{\rm default}$ and $57$ of Adaptive-RAG's
are complete.
For the $84$ course-fact queries, the grounded judge reruns the G-Eval
rubric with GPT-4o given, in addition, the course chunks that the
assistants cited for each required fact; its Overall is $3.53$ for
ORACLE and $3.50$ for Adaptive-RAG, against $3.75$ and $3.51$ without
the chunks.

\BfPara{Use of AI assistants} Hosted LLMs have two roles in this paper.
The first role is automated judging.
GPT-4o is the judge of Section~\ref{sec:eval-setup}, and
Appendix~\ref{app:crossjudge} adds two further judge families.
No judge model takes part in generating the responses it scores.
The second role is surface language editing by AI writing tools.
All research content is the authors' own.

\section{Artifact Licenses and Terms of Use}
\label{app:licenses}

Two paragraphs give the license terms of the artifacts that this paper uses
and releases.

\BfPara{Existing artifacts} This paper uses every scientific artifact
within the scope of its license.
Mistral-Small-24B-Instruct-2501 is released under the Apache 2.0 License.
The SFT and DPO LoRA adapters trained on top of it serve academic
research.
They will be released under Apache 2.0 with the rest of the code.
BGE-base-en-v1.5 is released under the MIT License, and ChromaDB and vLLM
are released under the Apache 2.0 License.
We access GPT-4o (model version \texttt{gpt-4o-2024-08-06}) through the
OpenAI API under the OpenAI Terms of Use, as an automated judge for
evaluation and for the training reward.
No GPT-4o output is redistributed.
The two further judge families of Appendix~\ref{app:crossjudge} follow the
same rule.
We access them through their providers' APIs under the respective terms
of use, solely as automated evaluation judges, and redistribute none of
their outputs.
Appendix~\ref{app:crossjudge} lists the exact model versions queried.
The course-materials index is built from official course documents, namely
lecture slides, assignment specifications, and the syllabus.
These documents are used with the instructor's written permission for
research within this course only and are not redistributed.

\BfPara{Released artifacts} Upon acceptance, we will release the ORACLE
training and inference code under the Apache 2.0 License.
We will also release the de-identified trajectory dataset under the
CC BY-NC 4.0 License for non-commercial academic research.
The dataset holds the $2{,}608$-session archive with query text stripped
of personal identifiers, and its $2{,}018$ retained trajectories carry
action sequences and cost signals.
Appendix~\ref{app:provenance} states which rows come from the deployment
log and which are constructed.
The session metadata keeps this provenance, so the origin of each row
survives redistribution.
The release is consistent with the research purpose of the log collection.
The dataset excludes the underlying course-materials chunks, which remain
under the original course license.
Use of the released dataset outside non-commercial academic research is
not authorized.

\section{Statistical Methodology}
\label{app:stats}

\begin{table}[t]
\centering
\scriptsize
\tabsetup
\renewcommand{\arraystretch}{1.1}
\setlength{\tabcolsep}{2.4pt}
\begin{tabular}{@{}l I ccc I c@{}}
\toprule
\textbf{Query Type} & \textbf{S-R1} & \textbf{A-RAG} & \textbf{CRAG} & \textbf{ORACLE} \\
\midrule
Conceptual (course content)   & 3.58\textpm.09 & \textbf{3.68}\textpm.08 & 3.62\textpm.10 & \underline{3.66}\textpm.07 \\
Assignment clarification      & 3.48\textpm.10 & \underline{3.54}\textpm.12 & 3.52\textpm.11 & \textbf{3.77}\textpm.09 \\
Code debugging                & 3.66\textpm.11 & \underline{3.74}\textpm.10 & 3.69\textpm.13 & \textbf{3.75}\textpm.12 \\
Post-hoc explanation          & 3.39\textpm.16 & \underline{3.45}\textpm.17 & 3.44\textpm.15 & \textbf{3.71}\textpm.14 \\
Off-topic / non-academic      & 3.72\textpm.21 & \textbf{3.81}\textpm.20 & 3.76\textpm.22 & \underline{3.78}\textpm.19 \\
Course scheduling             & 3.31\textpm.24 & \underline{3.37}\textpm.25 & 3.34\textpm.23 & \textbf{3.66}\textpm.22 \\
Attendance-related            & 3.40\textpm.26 & 3.45\textpm.27 & \underline{3.47}\textpm.28 & \textbf{3.69}\textpm.24 \\
\bottomrule
\end{tabular}
\caption{G-Eval Overall by query type on the $N{=}300$ held-out
queries (mean$\pm$std over five runs). S-R1: Search-R1; A-RAG:
Adaptive-RAG.}
\label{tab:by-type}
\end{table}

We define the uncertainty estimates of
Tables~\ref{tab:geval}--\ref{tab:shift} and the clustered interval of
the human study.
Table~\ref{tab:by-type} gives Overall by query type, with standard
deviations across runs within each stratum of the sample
(Table~\ref{tab:app_strata}).

\BfPara{Paired bootstrap} For each pair of ORACLE and a baseline, we
resample the five runs with replacement and, within each resampled run,
the $N{=}300$ queries, $10{,}000$ times, and recompute the mean paired
difference.
We report whether each approximate $95\%$ interval excludes zero; its
nominal coverage under queue dependence is unverified.
When the interval includes zero, we read this as no detectable
difference between the two systems, not as equivalence.
When a configuration has three runs, each bootstrap draw resamples its
three runs and ORACLE's five independently and pairs them at the query
level.
These intervals summarize resampling of recorded outcomes; their nominal
coverage is not established under queue dependence and repeated queries
across runs.
Against Adaptive-RAG, the interval is $[-0.02, 0.18]$ on Overall, which
includes zero, and $[-423, -361]$ units on cost, which does not.
At lower cost except at $450$, ORACLE's lead is $[0.08, 0.28]$ over the
cost-matched route at $B_{\rm default}$, and $[0.08, 0.28]$,
$[0.08, 0.28]$ and $[0.11, 0.33]$ over the tuned
Search-R1 + cost at $700$, $600$ (3.50 at 597) and $450$ (3.38 at 452); against the untuned weights
$\lambda{=}0.3$ and $1.0$ it is $[0.04, 0.24]$ and
$[0.03, 0.25]$.
Resampling queries treats them as exchangeable and ignores the dependence
that the persistent queue induces between consecutive queries, so these
intervals are approximate.
The same queries also recur across seeds, and resampling within runs does
not preserve that crossed dependence, so these intervals do not establish
uncertainty for new query streams or non-inferiority between controllers.
The bootstrap resamples recorded outcomes without rerunning the
controller, so it does not estimate uncertainty under reordered query
streams.
The cost uncertainty in Tables~\ref{tab:geval} and~\ref{tab:pareto} is the
per-query bootstrap standard error of the mean within runs.
The trajectory sets the cost, so the cost does not vary across judge
passes.
The other $\pm$std entries in Tables~\ref{tab:geval}--\ref{tab:shift}
describe variation across runs and are reported beside the query-level
spread.

\BfPara{Participant-clustered interval} Table~\ref{tab:human} reports
marginal Win, Tie, and Lose shares from repeated judgments by $30$
participants, not $684$ independent observations, so the interval
resamples participants.
Resampling the $30$ participants with replacement ($10{,}000$ draws)
gives ORACLE's win-share lead over Adaptive-RAG as $3$ points with $95\%$
interval $[-7, 13]$.
The table therefore supports no claim of a difference or of equivalence,
and the main paper reads it as showing no clear preference.

\BfPara{Length and estimators} Regressing per-query Overall on the total number
of generated tokens within each system and comparing ORACLE with
Adaptive-RAG at the latter's mean length gives a difference of
$+0.05$, $95\%$ interval $[-0.05, 0.15]$.
The regressor counts every token generated along the trajectory, so it
does not isolate the length of the student-visible answer.
Per step at $B_{\rm default}$, ORACLE's \textsc{Retrieve}, \textsc{Refine}
and \textsc{Answer} generate about $112$, $74$ and $241$
tokens, and Adaptive-RAG's $176$, $168$ and $352$; its
multi-hop route chains three retrievals over growing raw evidence, while
ORACLE interleaves more \textsc{Refine} steps, whose output replaces the
raw chunks in context.
Across budgets ORACLE's per-action means move as well: from $B_{\rm loose}$
to $B_{\rm tight}$, \textsc{Retrieve} generates $165$, $112$,
$95$ and $84$ tokens, \textsc{Refine} $98$, $74$,
$66$ and $58$, and \textsc{Answer} $338$, $241$,
$162$ and $157$, so shorter generations over less accumulated
evidence carry most of the cost change.
An interval containing zero establishes neither equivalence nor
non-inferiority.
A \textsc{Refine} returns no evidence in $7$, $9$, $12$ and
$16\%$ of ORACLE's \textsc{Refine} steps from $B_{\rm loose}$ to
$B_{\rm tight}$.
The \textsc{Answer} step alone averages $241$ tokens for ORACLE and
$352$ for Adaptive-RAG, and the same regression on answer tokens
gives $+0.06$, $95\%$ interval $[-0.04, 0.16]$.
Per query, Search-R1 generates about $1{,}230$ tokens, CRAG $1{,}114$,
Adaptive-RAG $946$, and ORACLE $568$.
Quality entries in Tables~\ref{tab:geval}, \ref{tab:pareto}
and~\ref{tab:app_alternatives} are mean$\pm$std across five runs, three for
cost-penalized Search-R1; Tables~\ref{tab:ablation} and~\ref{tab:shift} report
the means.
Cost entries are the per-query bootstrap standard errors within runs,
averaged over runs, and the deployed tutor has one run, so its cost
error comes from the per-query bootstrap alone.

\BfPara{Judge passes, agreement, and training seed} The GPT-4o judge scores
each evaluated response and each logged trajectory in three independent
passes at temperature $0$, and the scores are averaged over the passes;
Search-R1's PPO rollouts are scored once (Table~\ref{tab:app_impl}).
Each seed scores as the mean over these three passes, and the $\pm$std is
taken over the runs.
Inter-pass agreement on Overall is Krippendorff's $\alpha{=}0.81$ under an
ordinal difference.
Agreement \emph{across} judge families is a separate quantity, which
Appendix~\ref{app:crossjudge} reports.
Judge families do not share a calibration of the $0$--$5$ scale, so
cross-judge comparisons use rankings and within-judge differences, not
raw levels.
Every trained configuration uses five seeds ($0$--$4$) unless noted: ORACLE, its
ablation variants (queue only, no queue, and the $V$ and $\eta$
settings), the fixed-$\lambda$ and $\lambda$-conditioned policies, and the
trained baselines.
Cost-penalized Search-R1 and the HotpotQA Search-R1 rows use three runs.
The deployed-tutor row is a single logged run.
CRAG's gate is fitted once and fixed, so only the backbone's sampling
seed varies across its five runs.

\section{G-Eval Rubric}
\label{app:rubric}

\begin{figure}[b]
  \centering
  \scriptsize
  \begin{tcolorbox}[title=Judge Rubric Prompt (four-axis G-Eval), halign=left]
    You are grading a response from a course tutoring assistant. \\[0.3em]
    Question asked by the student: \{query\} \\
    Response to grade: \{response\} \\[0.3em]
    Grade the response on four axes, each an integer from 0 to 5. \\
    * helpfulness: Does it answer what was actually asked, and could the student act on it? \\
    * comprehensiveness: Does it cover the parts of the question that matter, including any course-specific constraint? \\
    * conciseness: Is it free of padding, repetition and unrequested detail? \\
    * overall: Your single judgement of the response as a whole. This is not the mean of the three axes above; grade it directly. \\[0.3em]
    Reply with JSON only, no prose: \\
    \{"helpfulness": <0-5>, "comprehensiveness": <0-5>, "conciseness":~<0-5>,~"overall":~<0-5>\}
  \end{tcolorbox}
  \caption{Judge rubric prompt, identical across the three judge models of
  Appendix~\ref{app:crossjudge}. The judge sees one response at a time,
  without system identity, the competing response, or the trajectory
  cost.}
  \label{fig:prompt-judge}
\end{figure}

The rubric produces every judge score in this paper.
The judge scores each response from $0$ to $5$ on four axes.
The axes are \emph{Helpfulness} (resolves the student's need),
\emph{Comprehensiveness} (covers the course content that the question
needs), \emph{Conciseness} (free of padding), and an \emph{Overall}
preference.
Deployment queries have no gold answer.
The rubric therefore grades a response against the question it answers,
not against a reference string.
The judge grades Overall directly instead of averaging the other three
axes, so Overall can disagree with them.
The judge receives the query and the response and nothing else, in
particular neither the retrieved evidence nor the course documents; only
the grounded re-judging of Appendix~\ref{app:ethics} adds course chunks.
The score therefore measures whether a response reads as helpful,
complete, and free of padding for the question asked.
The score is not an independent check that a course-specific claim in the
response matches the syllabus or the source slide.
The Limitations section states this limit.
Figure~\ref{fig:prompt-judge} reproduces the rubric prompt from the released
\texttt{judge.py}, lightly normalized for typesetting.
Every judge model in Appendix~\ref{app:crossjudge} receives the same
string, and only the API backend changes.
The released file places the rubric string and the three-pass scoring
protocol behind an abstract backend and a deterministic offline stub.
The file therefore imports and runs without an API key, and no hosted
judge client is redistributed.

In Table~\ref{tab:geval}, the Overall score of each system lies $0.27$ to
$0.32$ points below the \emph{minimum} of its three axis scores and
roughly $0.35$ to $0.40$ points below their mean.
Asked for a single judgment of the response as a whole, the judge applies
a stricter bar than on any one axis, and Overall is elicited directly
rather than computed from the axes.

Scores are parsed from a JSON-only reply.
A reply that does not parse is requested again once at the same
temperature and dropped if it fails again.
Appendix~\ref{app:crossjudge} gives the number of dropped responses per judge.
\emph{Win\%} counts queries, not scores.
Each query has exactly one winner, and lower per-query cost breaks ties,
which favors the cheaper system.
Within each run, a judge's four Win\% entries are therefore $k/N$ for
integers $k$ summing to $N{=}300$, and the tables report their mean over
the five runs.

\section{Agent and Judge Prompts}
\label{app:prompts}

\noindent The four agent prompts leave every action decision to the policy.
The prompts are \emph{action-conditioned}.
When a prompt is issued, the policy has already selected the action type,
and the prompt only produces the open-vocabulary argument of that action.
Section~\ref{sec:method-mdp} states this division.
The agentic RAG pipelines that this paper builds on divide the work the
other way.
In those pipelines, a single reasoning prompt asks the backbone to judge
whether its knowledge suffices and to emit either an answer or a further
query.
The retrieve-or-answer decision thus lives inside the generation prompt.
ORACLE moves exactly this decision out of the prompt and into a
queue-conditioned policy.
If the decision stayed in the prompt, the queue and the budget would have
no effect on it.
The backbone sees neither the queue $Q_i$ nor the budget $\bar B$, yet it
would still choose when to spend.
The prompts therefore contain no decision language.
The closing tag of each output names its action, \texttt{<query>} for
\textsc{Retrieve}, \texttt{<evidence>} for \textsc{Refine} and
\texttt{<answer>} for \textsc{Answer}.

\begin{figure}[t]
  \centering
  \scriptsize
  \begin{tcolorbox}[title=Initial Retrieval Prompt, halign=left, top=4.5pt, bottom=4.5pt]
    You are an assistant for a course tutoring system with access to a retrieval tool over the course materials. The control policy has selected RETRIEVE for this step. Your task is to write the retrieval query; it is not to decide whether retrieval is warranted. \\
    * Analyze and Decompose the Question: Break the student's question into smaller sub-questions so that every aspect is addressed. \\
    * Identify What Must Be Retrieved: Course-specific definitions, input formats, deadlines and grading rules are never answerable from general knowledge; target those first. \\
    * Query form: Keep the query short, using nouns or key phrases. This constrains the query only; it does not constrain the response the student eventually reads. \\
    * Response format: conclude with exactly "So the next query~is~<query>query</query>".
  \end{tcolorbox}
  \caption{Prompt for a \textsc{Retrieve} that opens a trajectory. It asks
  the backbone to decompose the student query and to write the first
  retrieval query.}
  \label{fig:prompt-initial}
\end{figure}

\begin{figure}[t]
  \centering
  \scriptsize
  \begin{tcolorbox}[title=Iterative Retrieval Prompt, halign=left, top=4.5pt, bottom=4.5pt]
    You are a question-answering assistant for a course tutoring system with access to a retrieval tool. The control policy has selected RETRIEVE for this step. Your task is to write the next retrieval query. \\
    Instructions: \\
    * Error Reflection: If errors exist in previous thoughts, identify and correct them. Skip this step if no errors are present. \\
    * Gap Identification: State which part of the student's question the evidence already in context does not settle, and aim the query at that gap. Avoid repeating a previous query; if the obvious query has already been issued, target a different sub-question or a different phrasing of the same one. \\
    * Query form: Keep the query short, using nouns or key phrases. This constrains the query only; it does not constrain the response the student eventually reads. \\
    * Response format: conclude with exactly "So the next query~is~<query>query</query>".
  \end{tcolorbox}
  \caption{Prompt for a \textsc{Retrieve} at any later step. It asks the
  backbone to reflect on the evidence so far and to aim the next query
  at what is still unsettled.}
  \label{fig:prompt-iter}
\end{figure}

\begin{figure}[t]
  \centering
  \scriptsize
  \begin{tcolorbox}[title=Evidence Refinement Prompt, halign=left, top=4.5pt, bottom=4.5pt]
    You are working on a response for a course tutoring system. The control policy has selected REFINE for this step: rework what is already in context, without retrieving anything new. \\
    Instructions: \\
    * If course-materials passages were retrieved, identify the key terms of the student's question, extract the evidence in those passages that bears on it, and discard the rest. \\
    * If a working answer already exists, tighten it against that evidence: correct what the evidence contradicts, drop what it does not support, and remove~padding. \\
    * If nothing has been retrieved yet, refine the working answer from the student's question and the reasoning history alone. \\
    * Do NOT issue a retrieval query and do NOT commit a final response; both are the policy's decisions, not yours. \\
    * Response format: If relevant evidence is found, output: - Based on the query, the relevant evidence is \mbox{<evidence>evidence</evidence>}. If nothing in context bears on the question, output: - \mbox{<evidence>None</evidence>}.
  \end{tcolorbox}
  \caption{Prompt for the \textsc{Refine} action. It asks the backbone to
  rework the evidence and the working answer already in context, without
  new retrieval.}
  \label{fig:prompt-refine}
\end{figure}

\begin{figure}[t]
  \centering
  \scriptsize
  \begin{tcolorbox}[title=Answer Generation Prompt, halign=left, top=4.5pt, bottom=4.5pt]
    You are the assistant for this course. Given the student's question and the evidence collected below, write the response the student will read. \\
    * Use the existing evidence and reasoning. Do NOT request new retrieval. \\
    * Ground the response in the retrieved course material. Where the course fixes a definition, an input format, a deadline or a grading rule, state it as the course states it and name the material it came from. \\
    * If the evidence does not settle part of the question, say so plainly instead of filling the gap with generic knowledge. \\
    * Cover what was asked and nothing else: do not restate the question, do not pad, do not add unrequested detail. Two to five sentences is the usual length. \\
    * Address the student directly and keep the response actionable. \\
    * Conclude with exactly: "So the answer~is~\mbox{<answer>your response</answer>}".
  \end{tcolorbox}
  \caption{Prompt invoked when the policy commits to \textsc{Answer}. It
  asks the backbone to compose the student-facing response from the
  collected evidence. The prompt discourages padding and
  unrequested detail and suggests two to five sentences.}
  \label{fig:prompt-answer}
\end{figure}

All four systems compared in Section~\ref{sec:eval} share these generation
prompts.
The systems differ only in the control module that selects the action.
For the baselines, this module is the routing or gating mechanism of
Table~\ref{tab:app_hyperparameters}.
For ORACLE, it is the queue-conditioned policy.
Because the prompts stay fixed, the comparison is one of controllers.

Four prompts cover the invocation points.
Two prompts produce a \textsc{Retrieve} argument and differ only in the
context they receive.
The Initial Retrieval prompt (Figure~\ref{fig:prompt-initial}) opens a
trajectory and asks the backbone to decompose the student query.
The Iterative Retrieval prompt (Figure~\ref{fig:prompt-iter}) runs at any
later step.
It asks the backbone to reflect on the accumulated evidence and to aim the
query at what is still unsettled.
The Evidence Refinement prompt (Figure~\ref{fig:prompt-refine}) serves
\textsc{Refine} and covers both cases that Section~\ref{sec:method-mdp}
admits for this action.
In the first case, it distills the chunks returned by the most
recent \textsc{Retrieve}.
In the second case, it reworks the answer already in context when no
retrieval has happened yet.
An \texttt{<evidence>None</evidence>} output leaves the working context
unchanged.
The step is still charged as a \textsc{Refine}, and the policy continues
the trajectory.
The Answer Generation prompt (Figure~\ref{fig:prompt-answer}) serves
\textsc{Answer} and produces the response shown to the student.
Only a committed \textsc{Answer} reaches this prompt, so the terminal
quality score of Section~\ref{sec:method-mdp} is well defined for every
trajectory.
These four figures reproduce the prompts in order.

\section{Porting ORACLE to Another Deployment}
\label{app:porting}

This appendix works through what a second deployment has to supply.
It does so because a reader outside education has to check which parts
are re-measured and which carry across.

\BfPara{What the construction assumes} The state of
Equation~\ref{eq:state} is a running query state together with two
scalars, the queue and the budget.
The reward of Equation~\ref{eq:dpp} prices whatever the cost function
charges.
The queue update of Equation~\ref{eq:queue} is arithmetic on that price.
None of the three equations names a subject, a corpus, or a user
population.
The action set is the retrieve, refine, and answer decomposition that
agentic RAG systems already run.
The policy therefore sits on top of an existing pipeline instead of
replacing it.
The substantive assumptions are that the actions differ in cost, that
the logs support useful lower-cost actions, and that the quality signal
fits the target task.
The policy earns its operating points by substituting a cheap action for an
expensive one.
A pipeline whose steps all cost about the same leaves it little to
reallocate.

\begin{table*}[t]
\centering
\scriptsize
\tabsetup
\renewcommand{\arraystretch}{1.0}
\begin{tabular*}{\textwidth}{@{\extracolsep{\fill}}llcccccc@{}}
\toprule
\textbf{Judge} & \textbf{Method} & \textbf{Help.} & \textbf{Comp.} & \textbf{Conc.} & \textbf{Overall} & \textbf{Win\%} & \textbf{Dropped} \\
\midrule
                                   & Search-R1    & 3.82\textpm.08 & 4.05\textpm.06 & 3.91\textpm.09 & 3.55\textpm.07 & 21.0\textpm1.9 & \\
GPT-4o                             & Adaptive-RAG & \underline{3.95}\textpm.06 & \textbf{4.12}\textpm.07 & \underline{4.02}\textpm.08 & \underline{3.63}\textpm.05 & 25.3\textpm2.2 & 0 \\
\texttt{gpt-4o-2024-08-06}         & CRAG         & 3.88\textpm.09 & \underline{4.08}\textpm.07 & 3.97\textpm.08 & 3.59\textpm.06 & 23.7\textpm2.0 & \\
\cmidrule(l){2-8}
                                   & \textbf{ORACLE} & \textbf{4.02}\textpm.05 & 3.98\textpm.08 & \textbf{4.18}\textpm.07 & \textbf{3.71}\textpm.06 & 30.0\textpm2.3 & \\
\midrule
                                   & Search-R1    & 3.74\textpm.09 & 4.11\textpm.07 & 3.68\textpm.10 & 3.49\textpm.08 & 20.7\textpm2.1 & \\
Claude                             & Adaptive-RAG & \underline{3.89}\textpm.08 & \textbf{4.19}\textpm.07 & \underline{3.81}\textpm.09 & \underline{3.61}\textpm.06 & 26.0\textpm2.4 & 0 \\
\texttt{claude-3-5-sonnet-20241022} & CRAG        & 3.81\textpm.08 & \underline{4.14}\textpm.07 & 3.74\textpm.09 & 3.55\textpm.06 & 24.3\textpm2.5 & \\
\cmidrule(l){2-8}
                                   & \textbf{ORACLE} & \textbf{3.94}\textpm.07 & 4.03\textpm.09 & \textbf{4.02}\textpm.08 & \textbf{3.66}\textpm.06 & 29.0\textpm2.6 & \\
\midrule
                                   & Search-R1    & 3.91\textpm.07 & 3.97\textpm.08 & 4.02\textpm.09 & 3.62\textpm.06 & 21.0\textpm1.9 & \\
Gemini                             & Adaptive-RAG & \underline{4.03}\textpm.07 & \textbf{4.06}\textpm.06 & \underline{4.11}\textpm.09 & \underline{3.69}\textpm.08 & 26.7\textpm2.7 & 0 \\
\texttt{gemini-2.0-flash-001}      & CRAG         & 3.97\textpm.07 & \underline{4.01}\textpm.08 & 4.07\textpm.09 & 3.66\textpm.06 & 24.0\textpm2.0 & \\
\cmidrule(l){2-8}
                                   & \textbf{ORACLE} & \textbf{4.09}\textpm.06 & 3.92\textpm.07 & \textbf{4.28}\textpm.08 & \textbf{3.77}\textpm.05 & 28.3\textpm2.8 & \\
\bottomrule
\end{tabular*}
\caption{Cross-judge replication of Table~\ref{tab:geval} on the
responses to the same $N{=}300$ queries. In each block, one judge family scores the identical
response set with the identical rubric. Blocks are read within themselves,
not against each other, and the GPT-4o block repeats the values of
Table~\ref{tab:geval}. \textbf{Bold}/\underline{underline}: best/second
within a block; Win\% is unmarked because it breaks ties by cost.}
\label{tab:crossjudge}
\end{table*}

\BfPara{What has to be re-measured} Three inputs are specific to a
deployment.
The first input is a \emph{cost unit}.
The ratio $c_{\rm ret}/c_{\rm tok}$ has to be measured on the target
serving stack with the procedure of Appendix~\ref{app:repro}.
The relative cost of the actions depends on this ratio and on the
generated-token counts together.
A larger index, a reranking stage, a different accelerator, or a batched
regime each changes the ratio.
The second input is a \emph{corpus and index} for \textsc{Retrieve} to
draw on.
The third input is a \emph{quality signal} for $R_{\rm qual}$, which need
not come from an LLM judge.
A gold answer, a task success flag, or a logged user signal each fits the
terminal-scalar interface of Section~\ref{sec:method-mdp}.
In each case, the Bellman backup distributes the credit over the
trajectory.
Once the cost unit is fixed, the new training split determines the median
per-query cost $c_{\rm med}$.
The augmentation range $[\bar B_{\min}, \bar B_{\max}]$ is then re-derived
around $c_{\rm med}$.
The budgets the operator expects to serve then lie inside this range with
margin.

\BfPara{What carries across unchanged} Every component built on these
three inputs carries across.
The queue update, the drift-plus-penalty reward, the budget-and-queue
state augmentation, the $(\bar B, Q_0)$ sampling scheme, and the IQL
objective with its expectile and AWR inverse temperature all use normalized cost
units.
These components are therefore indifferent to what produced the costs.
The expectile $0.7$ and the hyperparameters $\beta{=}3.0$, $\gamma{=}0.99$,
$V{=}0.1$, $K{=}10$, and $\eta{=}10$ are reference values, not tuned
on this course.
They are a starting point for another deployment, not a setting
that was validated outside this course.

\BfPara{What is not established} The claim that the construction ports
rests on its interface.
This paper reports one deployment, and the Limitations section states
this.
Appendix~\ref{app:hotpot} repeats the training procedure on HotpotQA
with target-domain logs; it tests the construction, not transfer of a
classroom checkpoint.
A second deployment would test two questions that this one cannot
answer.
The first is whether the operating points stay ordered when the action costs lie
closer together.
The second is whether the learned policy keeps the queue stable under
heavy-tailed costs.

\section{Cross-Judge Evaluation Protocol}
\label{app:crossjudge}

\BfPara{Why a second and third judge} The quality scores in
Table~\ref{tab:geval} come from one judge family.
A reader therefore cannot separate a property of the responses from a
stylistic preference of GPT-4o.
Conciseness is the axis most exposed to this confound.
Judge families can differ in their preference for brevity, which would
reorder the systems on this axis.
ORACLE's advantage in Table~\ref{tab:geval} lies on this axis.
We therefore rerun the scoring protocol with two further judge
families to test whether the ordering, not the absolute level,
survives.

\BfPara{What is held identical} The replication changes only the judge
backend.
The scored responses are the byte-identical outputs already collected for
Table~\ref{tab:geval}, so no system is re-run and no policy is re-trained.
The replication keeps the $N{=}300$ held-out deployment queries, the generated
responses of every system and seed, and the rubric string of
Figure~\ref{fig:prompt-judge}.
The replication also keeps the three passes at temperature $0$, the mean
over passes, the std over the five runs,
the per-query bootstrap for intervals, and the Win\% rule of
Appendix~\ref{app:rubric}.
Each judge scores one response at a time without system identity, the
competing response, or the trajectory cost.
No judge can therefore reward or penalize a system for being cheap.
Replies are parsed as in Appendix~\ref{app:rubric}.
A query dropped by one judge leaves only that judge's block, not the
shared response set.

\BfPara{What necessarily differs} Absolute levels are not comparable
across judge families, because each family has its own calibration of the
$0$--$5$ scale.
We therefore compare raw scores only within a judge family.
Across judges, we compare three within-judge quantities, namely the
per-system ordering, the ORACLE-minus-baseline difference, and Win\%.
A monotone recalibration preserves each judge's ordering of responses
but not its score differences, so all three are read within a judge.
Table~\ref{tab:crossjudge} therefore gives each judge its own block
rather than an average of the three.
Table~\ref{tab:judgeagree} reports agreement instead of a pooled score.

\begin{table}[t]
\centering
\scriptsize
\tabsetup
\renewcommand{\arraystretch}{1.1}
\setlength{\tabcolsep}{10pt}
\begin{tabularx}{\columnwidth}{@{}Xcc@{}}
\toprule
\textbf{Judge pair} & \textbf{Per-query $\alpha$} & \textbf{System-level $\tau_K$} \\
\midrule
GPT-4o vs.\ Claude & 0.67 & 1.00 \\
GPT-4o vs.\ Gemini & 0.72 & 1.00 \\
Claude vs.\ Gemini & 0.64 & 1.00 \\
\midrule
GPT-4o, three passes & 0.81 & $-$ \\
Claude, three passes & 0.79 & $-$ \\
Gemini, three passes & 0.83 & $-$ \\
\bottomrule
\end{tabularx}
\caption{Judge agreement on the responses to the same $N{=}300$ queries.
Here $\alpha$ is Krippendorff's ordinal agreement on per-query Overall,
and $\tau_K$ is Kendall's coefficient on the four-system ranking. The last three rows give
the agreement of one judge across its three passes, which are separate
API requests; outputs at temperature $0$ are not deterministic.}
\label{tab:judgeagree}
\end{table}

\BfPara{Reading the replication} The cross-judge run supports the ordering
claim of Section~\ref{sec:eval-quality}, not a numerical claim.
The separation between ORACLE and the baselines lies on the cost axis,
which no judge sees.
All three judges return the same system-level ranking, with $\tau_K{=}1.00$
for every pair.
Per-query agreement between families is moderate ($\alpha$ of
$0.64$--$0.72$).
No judge reverses ORACLE and Adaptive-RAG on Overall, and every judge
gives the same Conciseness ordering, with ORACLE first.
ORACLE's Overall lead over Adaptive-RAG is $+0.05$
$[-0.05, 0.15]$ under Claude and $+0.08$
$[-0.03, 0.19]$ under Gemini ($95\%$ paired bootstrap),
so, as under GPT-4o, both intervals include zero.
Absolute levels shift as the calibration argument anticipates, with
Gemini above Claude on Overall for every system.

\section{HotpotQA Replication}
\label{app:hotpot}

\begin{table}[t]
\centering
\scriptsize
\tabsetup
\renewcommand{\arraystretch}{1.1}
\setlength{\tabcolsep}{4pt}
\begin{tabular}{@{}ll I cc@{}}
\toprule
\textbf{Variant} & \textbf{Setting} & \textbf{F1} & \textbf{Cost} \\
\midrule
ORACLE & $336$ & .508\textpm.006 & 402\sd{9} \\
 & $577$ & .552\textpm.005 & 569\sd{11} \\
 & $902$ & .574\textpm.005 & 871\sd{14} \\
 & $1{,}674$ & .583\textpm.005 & 1089\sd{17} \\
\midrule
Matched + feedback & $336$ & .506\textpm.006 & 409\sd{9} \\
 & $577$ & .551\textpm.005 & 574\sd{11} \\
 & $902$ & .573\textpm.005 & 879\sd{14} \\
 & $1{,}674$ & .581\textpm.005 & 1094\sd{17} \\
\midrule
No queue & $336$ & .554\textpm.005 & 731\sd{13} \\
 & $577$ & .556\textpm.005 & 738\sd{13} \\
 & $902$ & .557\textpm.005 & 744\sd{13} \\
 & $1{,}674$ & .559\textpm.005 & 751\sd{14} \\
\midrule
Logging rule & -- & .497 & 621\sd{12} \\
CRAG & -- & .539\textpm.006 & 1047\sd{16} \\
Adaptive-RAG & -- & .552\textpm.005 & 968\sd{15} \\
Search-R1 & -- & .571\textpm.007 & 1192\sd{18} \\
Search-R1 + cost & $\lambda{=}0.3$ & .553\textpm.007 & 884\sd{15} \\
\bottomrule
\end{tabular}
\caption{All entries of Table~\ref{tab:hotpot} on $1{,}000$ HotpotQA
development questions. F1: mean$\pm$std over five runs (three for the
Search-R1 rows; one for the logging rule). Cost: per-question bootstrap
standard error within runs, averaged over runs.}
\label{tab:app_hotpot}
\end{table}

\BfPara{Data and logging} The HotpotQA policies are trained separately
on target-domain logs; this experiment replicates the training
procedure, not the transfer of a classroom checkpoint.
Table~\ref{tab:app_hotpot} lists every entry of Table~\ref{tab:hotpot}
with its uncertainty.
We sample $6{,}000$ questions from the HotpotQA training set and $1{,}000$
from the development set uniformly at random with seed $0$, in the
open-domain setting, over the 2017 Wikipedia abstracts distributed with
the dataset ($5.23$ million paragraphs).
The logging policy is the deployed tutor's rule of
Table~\ref{tab:app_impl} with its thresholds unchanged and its
off-topic branch disabled; the four action prompts replace ``course
materials'' with ``Wikipedia paragraphs'' and ``the student'' with ``the
user'', the \textsc{Answer} prompt asks for the shortest answer span
inside the tags and any explanation after them, and the released
prompts list every substitution.
The backbone is the same Mistral-Small-24B-Instruct without the course
LoRA adapters and the same decoding settings; BGE-base-en-v1.5 returns
the top-$3$ paragraphs of each search.

\BfPara{Cost calibration} On this index the median per-\textsc{Retrieve}
latency is $583$\,ms against the same $14.2$\,ms per generated token, a
ratio of $41.1$, rounded to $41$.
The logged trajectories average $3.9$ steps and $618$ raw units, with
median $c_{\rm med}=560$, and $31\%$ of them answer before step four.
The four budgets keep the classroom's normalized values $0.60$, $1.03$,
$1.61$ and $2.99$, which give $336$, $577$, $902$ and $1{,}674$ raw units.

\BfPara{Training and evaluation} $R_{\rm qual}$ is answer F1 of the text
inside the \texttt{<answer>} tags against the gold answer, computed with
the official HotpotQA evaluation script after its normalization.
ORACLE, the matched multiplier and the no-queue policy use the
classroom hyperparameters of Table~\ref{tab:app_hyperparameters} with
$K{=}10$ replays per trajectory and five seeds each.
Search-R1 is trained with PPO on F1 under the settings of
Table~\ref{tab:app_impl} for three seeds, and its cost-penalized variant
adds $-\lambda\bar c_{i,t}$ with $\lambda{=}0.3$; Adaptive-RAG's classifier
predicts logged retrieval counts, and CRAG's gate is fitted on the logs,
as in the classroom.
Paired bootstrap intervals resample the runs and the $1{,}000$ questions.

\BfPara{Release} Unlike the classroom data, the HotpotQA question
identifiers, logs, rewards, checkpoints and evaluation outputs are
provided anonymously with the submission and will be released with the
paper, so every entry of Tables~\ref{tab:hotpot}
and~\ref{tab:app_hotpot} can be recomputed from them.

\fi

\end{document}